\ifdefined\XeTeXversion\else\pdfoutput=1\fi %
\PassOptionsToPackage{table,dvipsnames}{xcolor}
\documentclass{dukecei}

\usepackage{amsmath,amsfonts,bm}

\def\eqref#1{equation~\ref{#1}}

\def\1{\bm{1}}

\DeclareMathAlphabet{\mathsfit}{\encodingdefault}{\sfdefault}{m}{sl}
\SetMathAlphabet{\mathsfit}{bold}{\encodingdefault}{\sfdefault}{bx}{n}

\usepackage{float}
\usepackage{placeins}
\usepackage{enumitem}
\usepackage{microtype}
\usepackage{tcolorbox}
\usepackage{tikz}
\usepackage{xspace}
\usepackage{url}
\hypersetup{colorlinks=true,linkcolor=NavyBlue,citecolor=NavyBlue,urlcolor=NavyBlue}
\usepackage[capitalize,noabbrev]{cleveref}

\usepackage{tabularx}
\usepackage{pdflscape}
\usepackage{afterpage}

\fancypagestyle{firstpagestyle}{%
  \fancyhf{}%
  \fancyhead[L]{\includegraphics[width=252pt]{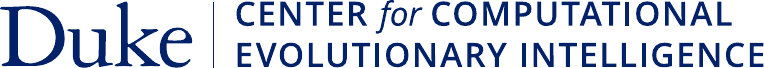}}%
  }

\newcommand{\METHOD}{Retire3D\xspace}

\definecolor{targetgray}{RGB}{105,105,105}
\definecolor{retireblue}{RGB}{91,132,163}
\colorlet{oursrow}{retireblue!8}

\newtcolorbox{takeaway}{colback=retireblue!4,colframe=retireblue!70,
  boxrule=0.6pt,arc=1.5pt,left=6pt,right=6pt,top=3pt,bottom=3pt}

\title{Retire3D --- Where Resolution Lives: \\
Local Scale Completion for Coarse-to-Fine 3D Generation}

\author{
    Yueyang~Zhong$^{*}$,
    Changchun~Zhou$^{*\dagger}$,
    Zhenhua~Xu,
    Endong~Dai,
    Chongxiang~Zhao,
    Jonathan~Ku,
    Jinghong~Luo,
    Vito~Wang,
    Yibo~Huang,
    Hai~Helen~Li,
    Yiran~Chen\\[1em]
    \normalsize Duke University
}

\begin{document}

\maketitle
\thispagestyle{firstpagestyle}
{\renewcommand{\thefootnote}{\ensuremath{*}}\footnotetext{Equal contribution.}%
 \renewcommand{\thefootnote}{\ensuremath{\dagger}}\footnotetext{Corresponding author: \texttt{changchun.zhou@duke.edu}}}

\begin{abstract}
Coarse-to-fine 3D generators commonly advance predicted surface regions
through a shared finest generation stage.  This uniform allocation conflicts with
a basic property of 3D geometry: geometric complexity is highly non-uniform
in space.  Broad, smooth surfaces can often be determined at a coarse scale,
whereas thin structures, sharp boundaries, holes, and junctions demand finer
precision. We formulate \emph{Local Scale Completion}: much of the fine stage
is spatially redundant, and fine-scale computation needs to complete only
where resolution is still missing. Exploiting this redundancy is difficult
because the fine stage generates all regions jointly; regions evaluated less
often must keep evolving and providing context, or the joint geometry breaks.
We introduce \METHOD, a training-free framework for spatially selective
evaluation within the high-resolution stage that retains every latent
coordinate. Only a fixed subset of tokens receives fresh evaluations on
ordinary steps, while all fine-scale states continue to evolve and supply
attention context: history-based propagation provides unevaluated
velocities, and residual checks schedule full reevaluations. The partition
is initialized from coarse-stage signals, and the framework is robust to how
it is chosen. On Direct3D-S2, \METHOD reaches a native-geometry fidelity of
$.927$ versus $.634$ for backbone-adapted Fast3Dcache, and at matched speed
it is the only spatial acceleration method that keeps the native shape. Its
gains compose with temporal caching and CFG distillation; combined with
TaylorSeer, it reaches a $1.528\times$ end-to-end speedup on TRELLIS.2.

\end{abstract}

\section{Introduction}
\label{sec:intro}

Coarse-to-fine 3D generators commonly advance predicted surface regions toward
a shared finest resolution. As spatial representations grow, controlling
local computation while preserving interactions across the full
representation becomes increasingly important. Modern sparse pipelines
make this tractable by
building spatial structure and concentrating computation around occupied
regions or within spatial and semantic neighborhoods
\citep{xcube2024,trellis2025,direct3ds2_2025,trellis2_2025}.
These mechanisms determine where geometry is represented and information
exchanged, not where
additional resolution remains necessary.  Resolution demand is local: a broad
wall may already be determined coarsely, while a nearby hole, thin support,
sharp edge, or junction may require the finest scale.  Once activated,
however, both regions generally traverse the same scale transitions.  The
missing decision is spatial: \emph{where can fine-stage evaluations be
reduced while preserving the jointly generated geometry?}

\begin{figure}[t]
  \centering
  \includegraphics[width=\linewidth]{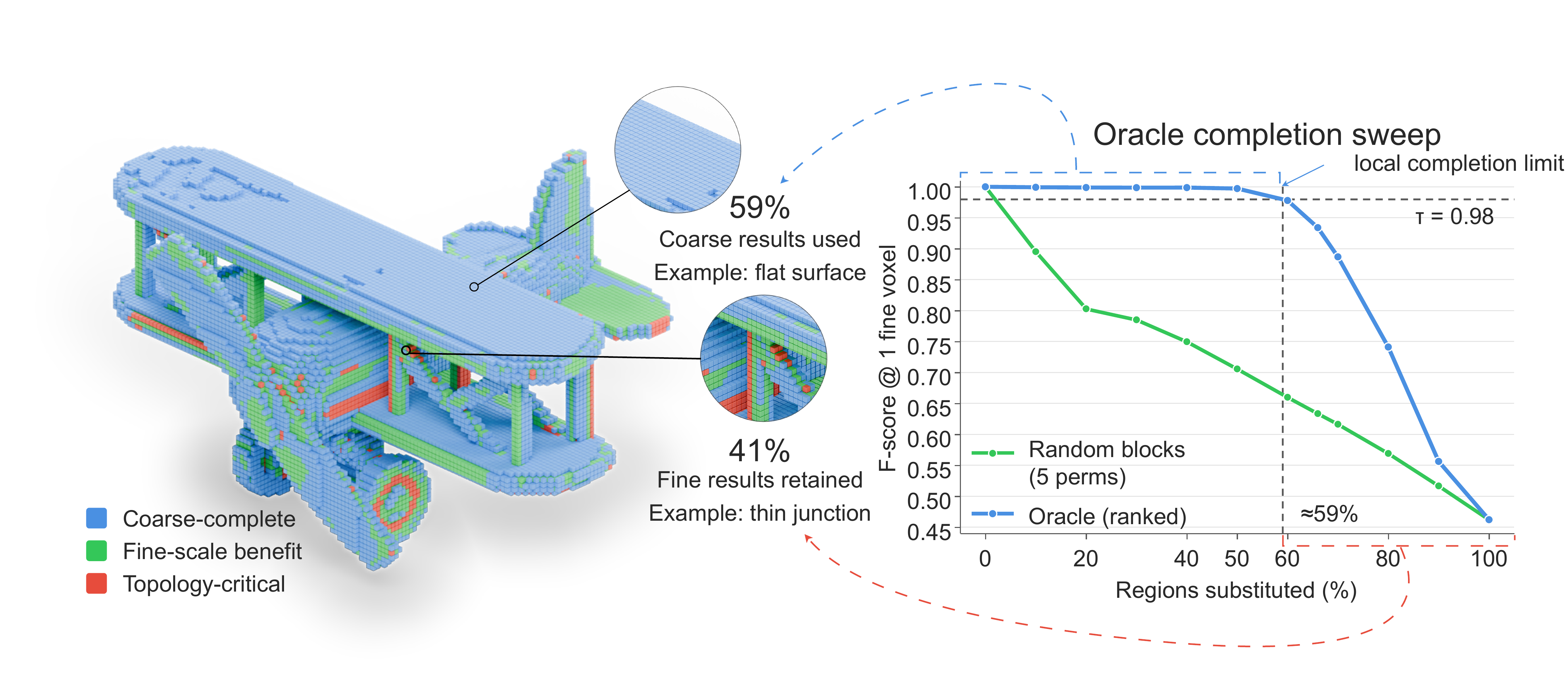}
  \caption{\textbf{Fine-scale geometric benefit is spatially non-uniform.}
  Left: coarse-complete (blue), fine-benefit (green), and topology-sensitive
  (red) regions. Right: oracle-ordered coarse substitution preserves
  one-fine-voxel F-score longer than random replacement, reaching $F=0.98$
  at about $59\%$ substitution. This diagnostic establishes spatial
  redundancy; it is not the deployed partition or a measurement of compute
  savings.}
  \label{fig:teaser}
\end{figure}

Figure~\ref{fig:teaser} probes this mismatch through a counterfactual
replacement experiment.  We progressively substitute propagated coarse
states for fine regions and measure F-score against the full fine result,
using a tolerance of one fine voxel.  In the displayed sweep, an oracle
ordering by measured refinement debt reaches the $0.98$ threshold at
approximately $59\%$ substitution, whereas random replacement loses quality
much earlier.  The spatial example and its insets illustrate how replacement
sensitivity varies across a smooth wing and a thin junction.  This diagnostic
shows that much of the fine stage is spatially redundant: large regions are
already determined by the coarse result, while a minority still needs
fine-scale evaluation.  It is not a timing measurement or an
inference-time completion predictor.

Turning this redundancy into savings is difficult, because the fine stage
generates all regions jointly.  Regions evaluated less frequently must
continue evolving and providing context to the regions still being refined;
spatial token-reduction methods that reuse stale states lose much of the
native structure (\cref{sec:exp-main}).

We formulate \emph{Local Scale Completion}: fine-scale computation should
follow remaining local geometric demand. \METHOD operationalizes this
principle through spatially selective evaluation within the high-resolution
stage. Selected regions advance through prediction
between fresh evaluations, while all high-resolution coordinates and latent
states remain in the joint sampling process.

\METHOD is a training-free realization of this principle. Its core keeps
the complete high-resolution state in the sampling process: retired tokens
advance through history-based propagation and stay in attention context,
and residual-triggered reevaluation renews the propagated state when it
drifts (\cref{fig:method}). A fixed partition decides which tokens receive
fresh evaluations on ordinary steps; it is initialized from coarse-stage
signals, and the framework reaches the same fidelity with random partitions.

\textbf{Our contributions are:}
\begin{itemize}[leftmargin=1.5em,itemsep=1pt,topsep=2pt]
  \item We show that the fine stage of coarse-to-fine 3D generation is
  spatially redundant: most fine regions are already determined by the
  coarse result.
  \item We introduce \METHOD, a training-free framework that makes spatially
  selective evaluation preserve the native geometry. Retired tokens keep
  evolving through history-based propagation and stay in attention context,
  and residual-triggered refresh renews the propagated state. On
  Direct3D-S2 it is the only spatial acceleration method that keeps the
  native shape at matched speed, and it composes with temporal caching and
  CFG distillation.
  \item We evaluate two coarse-to-fine 3D generators by fidelity to the
  native output, direct measurement of local structural damage, and
  end-to-end cost.
\end{itemize}

\section{Related Work}
\label{sec:background}
\label{sec:related}

\begin{figure}[t]
  \centering
  \includegraphics[width=\linewidth]{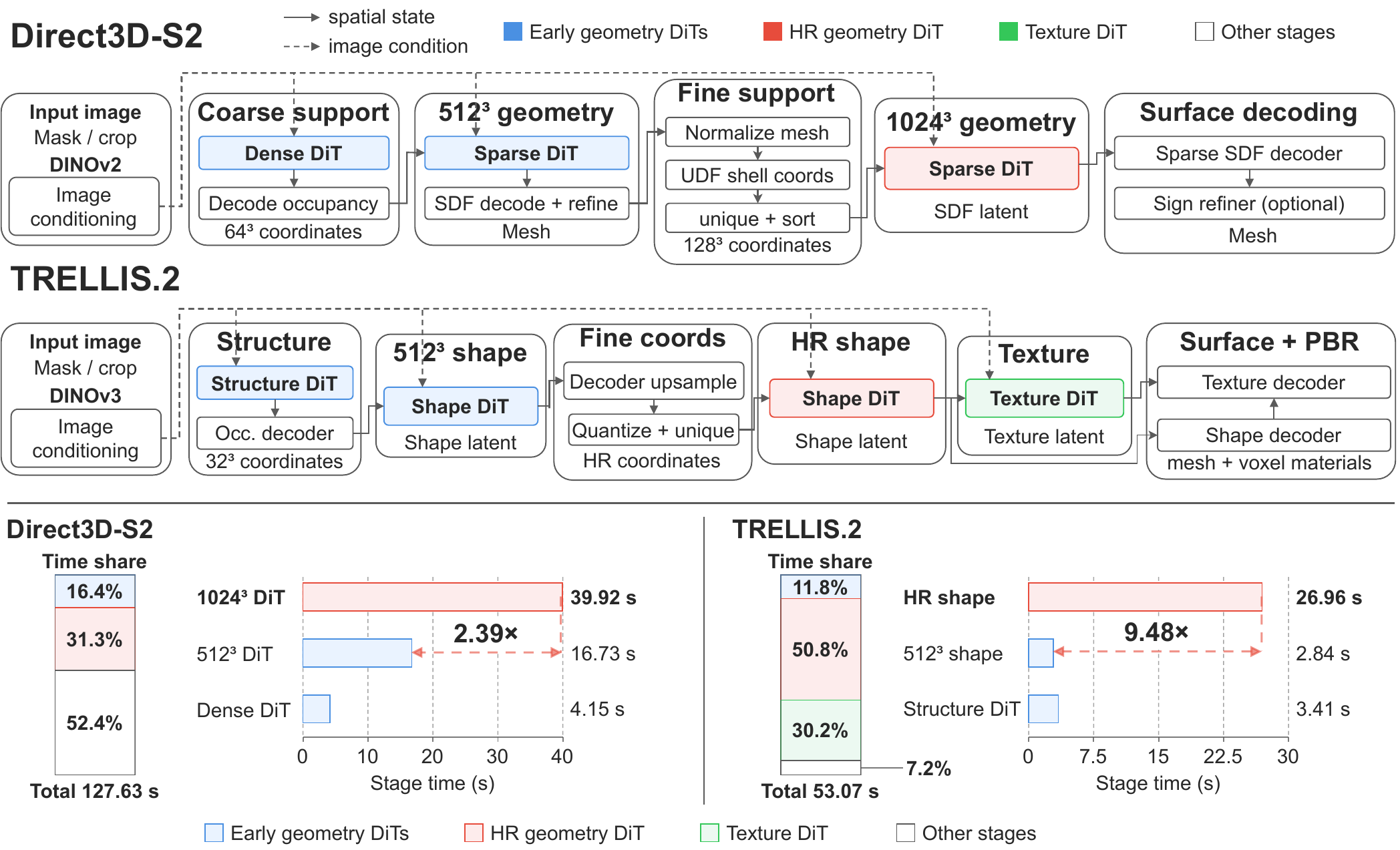}
  \caption{\textbf{Native pipelines and stage costs.}
  Solid arrows pass spatial states; dashed arrows supply image conditioning.
  Resolutions denote coordinate/output grids. Bottom: mean times and shares
  over three objects with three runs each. Blue: coarse/low-resolution
  geometry DiTs; red: high-resolution geometry DiTs; green: texture.
  High/low ratios are stage-time ratios, not speedups; axes are scaled
  separately (\cref{app:protocol}).}
  \label{fig:backbone-cost}
\end{figure}

\paragraph{High-resolution 3D generation.}
Unstructured latent-set representations
\citep{shape2vecset2023,michelangelo2023} support generators such as
CLAY, Hunyuan3D~2.0, and TripoSG
\citep{clay2024,hunyuan3d2_2025,triposg2025}.
Spatially structured pipelines instead build geometry coarse to fine:
XCube uses hierarchical voxel grids; TRELLIS and TRELLIS.2 use structured
latents; Direct3D-S2 refines spatial coordinates; and SAM~3D reconstructs
geometry, appearance, and layout
\citep{xcube2024,trellis2025,trellis2_2025,direct3ds2_2025,sam3d2025}.
These hierarchies organize geometry while exposing coarse spatial evidence
before expensive fine sampling. Direct3D-S2 constructs fine coordinates
from a decoded $512^3$ surface; TRELLIS.2 obtains fine support through
coarse-shape decoder subdivision. In our profiling pilot, high-resolution
geometry DiTs account for $31.3\%$ and $50.8\%$ of their native latency,
respectively (\cref{fig:backbone-cost}). Coarse-to-fine generation thus
provides both prior information for allocation and a substantial fine-stage
cost to target; conditioning, coordinate construction, and decoding remain
in the end-to-end measurement.

\paragraph{Efficient 3D generation.}
Existing work reduces sampling steps, reuses intermediate computation,
or accelerates decoding. Distillation enables few-step generation
\citep{progressivedistillation2022,consistencymodels2023,turbo3d2025};
FlashVDM also accelerates volume decoding \citep{flashvdm2025}.
Among training-free methods, Hash3D reuses cross-view/time features
\citep{hash3d2025}; Fast3Dcache allocates caching using voxel stability and
velocity changes \citep{fast3dcache2025}; Fast-SAM3D combines modality-aware
step caching, spatiotemporal token selection, and decoder aggregation
\citep{fastsam3d2026}. The latter methods already exploit heterogeneous
computation demands. Our focus is how less-evaluated spatial states can
keep evolving and participating in joint generation, so that fine-stage
evaluations can be reduced without breaking the native geometry.

\paragraph{Temporal reuse and prediction.}
DDIM and DPM-Solver improve sampling efficiency
\citep{ddim2021,dpmsolver2022}, while DeepCache reuses intermediate
features \citep{deepcache2024}. TeaCache and EasyCache use change estimates
to guide reuse \citep{teacache2025,easycache2025}; TaylorSeer forecasts
features with finite differences \citep{taylorseer2025}, and DiCache
uses shallow probes for cache timing and prediction \citep{dicache2026}.
These methods exploit redundancy across sampling steps. We consider a
complementary dimension: which spatial rows require fresh computation
within evaluations that still execute. Spatial selection can therefore
be composed with temporal caching, with its benefit depending on the
cache schedule and state maintenance.

\paragraph{Spatially adaptive computation.}
Token merging reduces spatial redundancy \citep{tomesd2023}; ToCa
selectively caches token features \citep{toca2025}; SADA adapts temporal
and spatial sparsity \citep{sada2025}; and RALU schedules regional
upsampling \citep{ralu2026}. More closely related, RAS varies regional
evaluation frequency, retaining cached K/V and inserting dense steps
\citep{ras2026}. Selective evaluation thus requires not only token
selection but also context from unevaluated regions. \METHOD initializes
a stage-long partition at the coarse-to-fine boundary and rebuilds
embeddings from the evolving full latent to provide approximate context,
rather than directly reusing the last-evaluated K/V of retired regions.

\paragraph{From selective computation to local retirement.}
Prior work shows that regions need not receive equally frequent network
evaluations \citep{toca2025,ras2026}. In coarse-to-fine 3D generation, a specific question remains:
how can coarse information available before fine sampling guide subsequent
computation while maintaining joint shape evolution? Coarse states provide
clues about local geometry and generative change, but reducing a region's
evaluations does not imply that it stops changing or influencing other
regions through attention \citep{toca2025}. If less-evaluated states stagnate, both their evolution and the
context they supply may become inconsistent with the rest of the shape.
Local allocation must therefore consider not only where to reduce
evaluations, but also how to maintain those regions' states and
interactions. We introduce \METHOD as an approach to this local
computation-allocation problem in coarse-to-fine 3D generation.

\section{Retire3D}
\label{sec:method}

\begin{figure}[t]
  \centering
  \begin{tikzpicture}
    \node[anchor=south west,inner sep=0] (fig3) at (0,0)
      {\includegraphics[width=\linewidth]{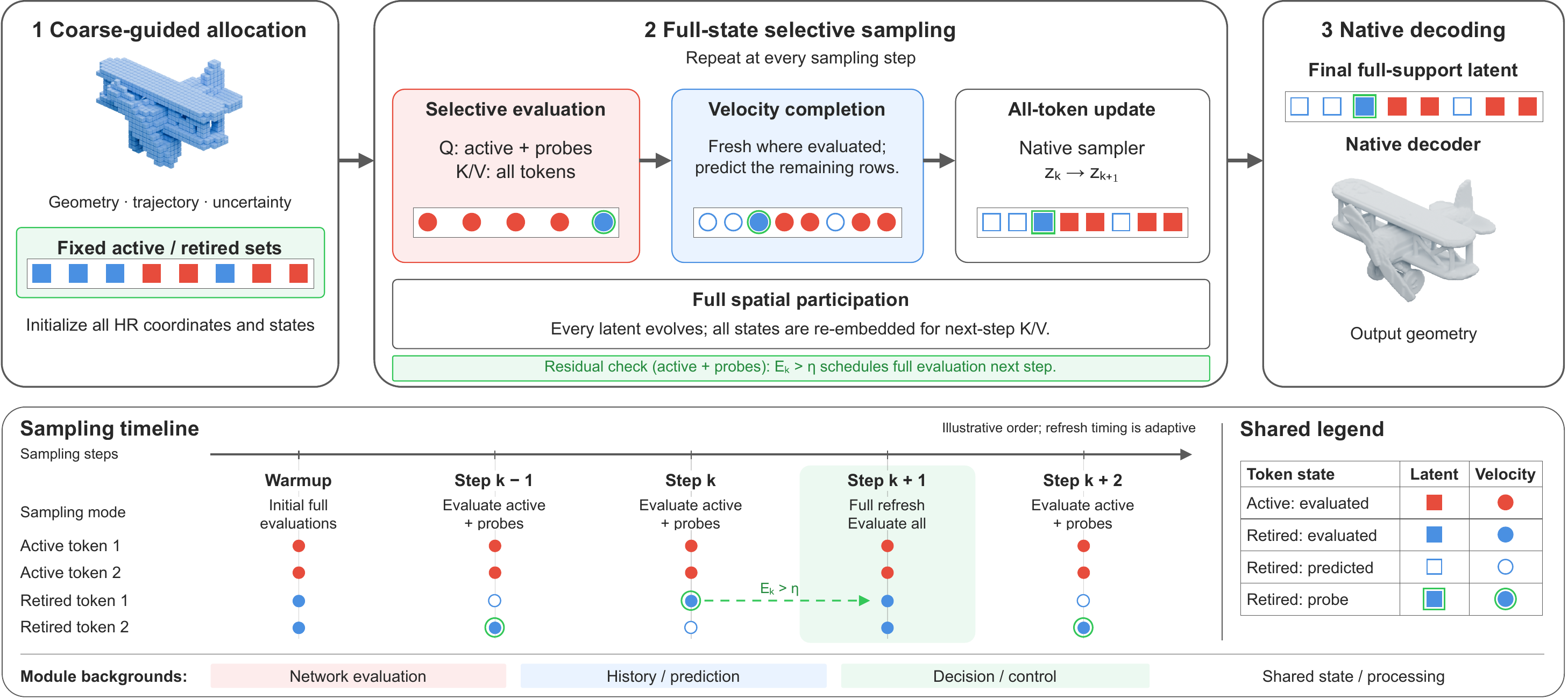}};
    \begin{scope}[x={(fig3.south east)},y={(fig3.north west)}]
      \fill[white] (12/1944,1-61/867) rectangle (407/1944,1-20/867);
      \node[text=black!84,font=\sffamily\bfseries\fontsize{5.5}{6}\selectfont]
        at (209.5/1944,1-40.6/867) {1\ \ Partition initialization};
    \end{scope}
  \end{tikzpicture}
  \caption{\textbf{Retire3D overview.}
  At each step, fresh and history-predicted velocities jointly advance the
  complete latent, and all regions continue supplying attention context.
  Residual checks schedule full reevaluations. A fixed partition, initialized
  from coarse evidence, selects the tokens evaluated on ordinary steps. The final state enters the native decoder.
  The timeline and airplane renderings illustrate the method.}
  \label{fig:method}
\end{figure}

\METHOD addresses the local-allocation problem discussed in \cref{sec:related}
within a native coarse-to-fine sampler. Its central design separates
\emph{spatial participation} from \emph{fresh network evaluation}: every
high-resolution latent continues to evolve and supply context, while only
a fixed subset of tokens receives a fresh network evaluation on ordinary
steps. Full-state evolution (\cref{sec:method-sampling}) and
residual-triggered refresh (\cref{sec:method-refresh}) form the core of the
method; the partition that selects the evaluated subset is initialized at the
scale boundary (\cref{sec:method-score}). These operations form one
sampling loop over the native spatial representation (\cref{fig:method}).

\subsection{Full-State Evolution under Selective Evaluation}
\label{sec:method-sampling}

Let $\Omega$ contain the $N$ high-resolution token coordinates constructed
by the native pipeline. A fixed partition splits them into an active set
$\mathcal A$ and a retired set $\mathcal R$ with $|\mathcal R|=\rho N$
(\cref{sec:method-score}). Active and retired denote evaluation schedules
only: both sets retain their fine-scale coordinates, evolve throughout
sampling, and participate in attention context.
Let $z_k$ be the complete latent at sampling time $\tau_k$ and
$\mathcal Q_k$ the coordinates evaluated at that step. An ordinary step
uses $\mathcal Q_k=\mathcal A\cup\mathcal P_k$, where $\mathcal P_k$
is a small set of retired probes; a full reevaluation uses
$\mathcal Q_k=\Omega$. The same update rule applies in both cases:
\begin{equation}
  \begin{aligned}
    \widetilde v_{k,i}
      &=\begin{cases}
          v^{\mathrm{eval}}_{k,i}, & i\in\mathcal Q_k,\\
          \widehat v_{k,i}, & i\notin\mathcal Q_k,
        \end{cases}\\
    z_{k+1}&=\operatorname{Step}_{\mathrm{native}}
       (z_k,\widetilde v_k;\tau_k,\tau_{k+1}).
  \end{aligned}
  \label{eq:full-state-update}
\end{equation}
Thus retirement changes the source of a token's velocity, while the native
sampler advances every token. Implementing this update requires both
context for the queried rows and velocities for the unqueried rows.

\paragraph{Context from the evolving state.}
At each step, we rebuild embeddings from all rows of $z_k$.
Queried rows use native attention connectivity with full spatial K/V
membership:
\begin{equation}
  O_{\mathcal{Q}_k}=\operatorname{Attn}_{\mathrm{native}}
  \left(Q_{\mathcal{Q}_k},K_{\Omega},V_{\Omega}\right).
  \label{eq:query-subset-attention}
\end{equation}
Unqueried rows skip query-side attention and MLP updates. Their input
embeddings are held within that forward, and each layer applies its own
modulation and K/V projections to those embeddings. After
\cref{eq:full-state-update}, the next step rebuilds them from $z_{k+1}$.
Retired context therefore follows the evolving latent instead of reusing
last-evaluated K/V tensors, as in RAS \citep{ras2026}.
These projections preserve contextual participation while approximating
the features that full-depth evaluation would produce; a more faithful
context further improves fidelity (\cref{sec:exp-ablation}).

\paragraph{History-based propagation.}
For an unqueried token $i$, let $a,b$ index its two latest actual velocity
evaluations. Our evaluated configuration uses first-order finite-difference
prediction \citep{taylorseer2025,fastsam3d2026}:
\begin{equation}
  \widehat{v}_{k,i}=v_{a,i}
  +\frac{\tau_k-\tau_a}{\tau_a-\tau_b}
   \left(v_{a,i}-v_{b,i}\right).
  \label{eq:velocity-prediction}
\end{equation}
Only actual evaluations update the history; with fewer than two, the
predictor holds the latest evaluated velocity. Zeroth-order holding is an
equally valid rule; at the same cost it reaches higher native fidelity, and
both are reported in \cref{tab:main}.
In either case, \cref{eq:full-state-update} keeps retired latents on an
evolving trajectory. This couples the velocities used for their own
updates to the state from which their next-step context is constructed.

\subsection{Renewing Evaluations during Sampling}
\label{sec:method-refresh}

The partition sets which tokens are evaluated on ordinary steps; fresh
evaluations renew the information used to propagate the full state. To determine when
to renew it globally, we rotate retired probes across spatial and
geometric-risk strata and compare predicted velocities with fresh ones:
\begin{equation}
  \begin{aligned}
    e_{k,i}
      &=\frac{\lVert v^{\mathrm{eval}}_{k,i}
              -v^{\mathrm{pred}}_{k,i}\rVert_2}
              {\max(\lVert v^{\mathrm{eval}}_{k,i}\rVert_2,\epsilon_k)},\\
    E_k
      &=\max\!\left\{
          q_{0.9}(e_{k,\mathcal{A}}),
          q_{0.9}(e_{k,\mathcal{P}_k})
        \right\}.
  \end{aligned}
  \label{eq:refresh-residual}
\end{equation}
Here $\epsilon_k$ stabilizes normalization and $q_{0.9}$ is the 90th
percentile. For active tokens, a separate monitor predictor uses history
renewed only at full refreshes, measuring drift over the refresh interval
rather than only since the previous step. Retired probes use their own
evaluation histories.

If $E_k>\eta$, the next step evaluates all tokens. A final-step trigger
instead causes immediate full reevaluation before committing the update.
Warm-up and guidance-mode changes also force full evaluation.
Refresh renews histories while preserving the partition. The residual
monitors velocity-prediction error; its relationship to the resulting
geometry is evaluated empirically in \cref{sec:exp-ablation}.

\paragraph{Efficient execution.}
Query-subset execution, reusable indexing, and reduced data movement
realize this loop. Retained context still incurs computation, so fewer
queries do not imply proportional runtime savings. The final full-support
latent enters the native decoder. End-to-end measurements include
selection, propagation, probes, refreshes, and context computation;
executed query counts are reported separately.

\subsection{Initializing the Partition}
\label{sec:method-score}

The partition is fixed within the stage, and $\rho$ sets the fraction of
retired tokens. We initialize it from the preceding coarse stage, which
provides inexpensive evidence before fine sampling begins. Geometric
variation $G$, generative trajectory change $C$, and surface or subdivision
uncertainty $U$ are mapped onto the coordinates in $\Omega$ and combined:
\begin{equation}
  S_i=w_g\bar{G}_i+w_c\bar{C}_i+w_u\bar{U}_i,
  \qquad \mathcal{R}=\operatorname{Bottom}_{\rho N}(S).
  \label{eq:score}
\end{equation}
The signals reuse native coarse-stage outputs without an extra network pass.
Because every token keeps evolving and supplying context, the framework does
not depend on this particular choice: random partitions of the same size reach
the same native fidelity (\cref{sec:exp-ablation}).
\Cref{app:implementation} gives the mappings and settings.

\section{Experiments}
\label{sec:exp}

We examine local computation allocation at three levels: end-to-end
generation, composition with temporal caching, and the state-maintenance
and reevaluation choices that govern selective sampling.

\subsection{Evaluation Setup}
\label{sec:exp-setup}

\paragraph{Setting.}
We accelerate fine geometry on Direct3D-S2 and high-resolution geometry
and texture on TRELLIS.2, using their native target settings and a single
NVIDIA L40S per job. Baselines are backbone-adapted Fast3Dcache,
Fast-SAM3D, and RAS \citep{fast3dcache2025,fastsam3d2026,ras2026}.
All methods share FlashAttention; applicable query-subset methods receive
the same kernel implementation. Throughout the main comparison, we use
the same \METHOD configuration for all objects: $\rho=.95$, first-order
propagation, and residual threshold $.30$. Settings and adaptation scope appear in
\cref{app:implementation}.

\paragraph{Evaluation.}
On Toys4K \citep{stojanov2021toys4k}, we select one object from each of
100 categories, one canonical view, and one seed per object.
Reconstruction metrics are Chamfer Distance (CD), F-score at $0.05$
($F_{.05}$), and volumetric IoU, following unit-cube normalization and
ICP alignment \citep{trellis2025,direct3ds2_2025,hunyuan3d2_2025}.
To assess fidelity to the unaccelerated generator, we also compare with the same
backbone/seed's native mesh: $F_{\rm nat}$ uses a one-fine-voxel tolerance
in fixed coordinates; $C_\times$ and $A_\times$ are component and face-count
ratios. Efficiency is end-to-end speedup and peak memory.
Timing targets 20 objects stratified by latent size, with interleaved
native brackets, medians within objects, and geometric means across
objects. Available counts, exclusions, and metric details are in
\cref{app:protocol,app:metrics}.

\subsection{End-to-End Generation}
\label{sec:exp-main}
\begin{table}[t]
\caption{\textbf{Quantitative comparison on 100 Toys4K objects.}
We compare reconstruction quality, fidelity to native outputs, and end-to-end
efficiency on Direct3D-S2 and TRELLIS.2. ``+ holding'' replaces first-order
propagation with velocity holding; all other settings are identical.
Evaluation protocols and sample counts are in \cref{app:protocol,app:metrics}.
$^\ddagger$Timed in a later run with the same protocol, in which the
first-order configuration measured $1.071\times$ and $1.226\times$.}
\label{tab:main}
\centering\small
\setlength{\tabcolsep}{4pt}
\begin{tabular}{l ccc ccc cc}
\toprule
& \multicolumn{3}{c}{Comparability} & \multicolumn{3}{c}{Fidelity to vanilla}
& \multicolumn{2}{c}{Cost} \\
\cmidrule(lr){2-4}\cmidrule(lr){5-7}\cmidrule(lr){8-9}
Method & CD$\downarrow$ & $F_{.05}\uparrow$ & vIoU$\uparrow$
& $F_{\rm nat}\uparrow$ & $C_\times\downarrow$ & $A_\times\!\to\!1$
& Speed$\uparrow$ & Mem\,(GiB)$\downarrow$ \\
\midrule
\multicolumn{9}{l}{\textbf{Direct3D-S2}}\\
vanilla        & .0445 & 72.81 & .506 & 1.000 & 1.00 & 1.000 & $1.000\times$ & 20.6 \\
Fast3Dcache    & .0452 & 72.71 & .500 & .634 & 67.7 & 1.241 & $1.081\times$ & 20.7 \\
Fast-SAM3D     & .0477 & 71.03 & .485 & .242 & 40.8 & 1.229 & $\mathbf{1.158\times}$ & 20.8 \\
RAS            & .0454 & 72.56 & .457 & .297 & 235.5 & 1.406 & $1.036\times$ & 25.6 \\
\rowcolor{oursrow}\METHOD & .0452 & 72.12 & .496 & .927 & $\mathbf{2.26}$ & 1.023 & $1.062\times$ & 20.6 \\
\rowcolor{oursrow}\quad + holding & .0450 & 72.30 & .495 & $\mathbf{.943}$ & 2.48 & $\mathbf{1.022}$ & $1.071\times^\ddagger$ & 20.7 \\
\midrule
\multicolumn{9}{l}{\textbf{TRELLIS.2}}\\
vanilla        & .0969 & 35.29 & .169 & 1.000 & 1.00 & 1.000 & $1.000\times$ & 7.7 \\
Fast3Dcache    & .0946 & 37.14 & .164 & .747 & 117.6 & .688 & $1.446\times$ & 5.8 \\
Fast-SAM3D     & .0938 & 36.44 & .149 & .082 & 78.2 & .826 & $\mathbf{1.767\times}$ & 7.1 \\
RAS            & .0987 & 34.73 & .161 & $\mathbf{.978}$ & $\mathbf{1.70}$ & $\mathbf{1.004}$ & $1.125\times$ & 12.6 \\
\rowcolor{oursrow}\METHOD & .0970 & 35.66 & .172 & .882 & 23.8 & .955 & $1.225\times$ & 7.4 \\
\rowcolor{oursrow}\quad + holding & .0970 & 35.22 & .169 & .917 & 22.6 & .935 & $1.223\times^\ddagger$ & 7.3 \\
\bottomrule
\end{tabular}
\end{table}

\paragraph{Quantitative results.}
Ground-truth reconstruction metrics remain close across configurations
(\cref{tab:main}), but fidelity to native generation separates their
effects. On Direct3D-S2, \METHOD achieves $F_{\rm nat}=.927$, versus
$.634$ for backbone-adapted Fast3Dcache, with $C_\times=2.26$
rather than $40$--$235$. This fidelity-oriented operating point gives
$1.062\times$ end-to-end speedup at native memory usage.
On TRELLIS.2, \METHOD reaches $1.225\times$ at $7.4$\,GiB with
$F_{\rm nat}=.882$. RAS occupies a higher-fidelity, higher-cost point
($.978$, $1.125\times$, $12.6$\,GiB), while Fast3Dcache and Fast-SAM3D
offer higher speedups with lower native fidelity.
Selective evaluation therefore provides a useful operating point whose
balance depends on the backbone's sampling and execution costs.

\begin{table}[t]
\caption{\textbf{Speed-matched comparison and local structural damage.}
Direct3D-S2, 50 held-out objects. Baseline budgets are adjusted toward our
speed; we show the Fast3Dcache budget nearest to it and each method's
published budget. Local damage is the largest region of visibly wrong
surface (rendered normals, four fixed views) or of missing/extra surface
(at the $F_{\rm nat}$ tolerance); an object is severe if it exceeds $2\%$.
Both backbones and all budgets are in \cref{app:quantitative}.}
\label{tab:matched}
\centering\small
\setlength{\tabcolsep}{4pt}
\begin{tabular}{l c c c c c}
\toprule
& & & \multicolumn{3}{c}{Local damage} \\
\cmidrule(lr){4-6}
Method (budget) & $F_{\rm nat}\uparrow$ & Speed
& Severe, visible$\downarrow$ & Severe, surface$\downarrow$ & Median visible$\downarrow$ \\
\midrule
Fast3Dcache (nearest, $\times0.125$) & .841 & $1.085\times$ & 11/50 & 19/50 & 0.8\% \\
Fast3Dcache (published)              & .630 & $1.108\times$ & 39/50 & 31/50 & 4.5\% \\
Fast-SAM3D (published)               & .216 & $1.189\times$ & 48/50 & 40/50 & 8.4\% \\
RAS (published)                      & .281 & $1.048\times$ & 48/48 & 36/48 & 47\%  \\
\rowcolor{oursrow}\METHOD            & $\mathbf{.929}$ & $1.078\times$ & $\mathbf{3/50}$ & $\mathbf{2/50}$ & $\mathbf{0.2\%}$ \\
\bottomrule
\end{tabular}
\end{table}

\paragraph{Speed-matched comparison and local damage.}
The published budgets differ in speed, so we also adjust each spatial
baseline's budget toward our speed (\cref{tab:matched}). On Direct3D-S2,
the best Fast3Dcache budget reaches $F_{\rm nat}=.841$ at
$1.085\times$, $8.8$ points below \METHOD (95\% CI $[6.9,10.8]$);
interpolated to $1.078\times$, RAS reaches $.411$. Component counts do
not localize damage, so we measure it directly as the largest region of
visibly wrong or missing surface. Severe local damage occurs on 3 of 50
objects with \METHOD and on 11--48 for the spatial baselines, and the
median visible error is $0.2\%$ of the silhouette. Among spatial
acceleration methods, \METHOD is the only one that keeps the native shape
at this speed. Damage counts for both backbones are in \cref{tab:damage}.

\begin{figure}[t]
\centering
\includegraphics[width=\linewidth,trim=0 740bp 0 0,clip]{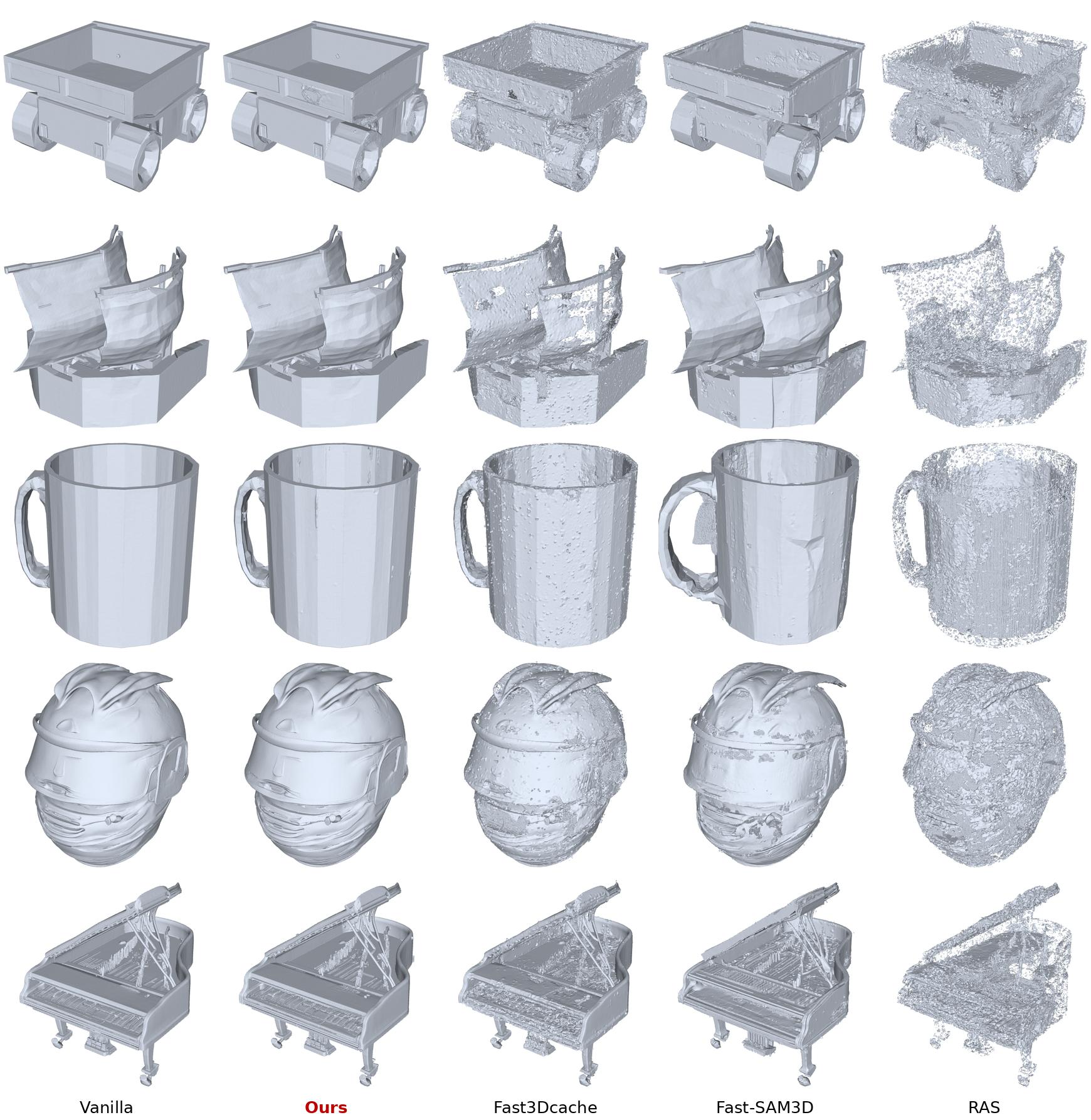}\\[-2pt]
\includegraphics[width=\linewidth,trim=0 0 0 1750bp,clip]{figures/figure4/figure4_d3s2.png}
\caption{\textbf{Direct3D-S2 qualitative comparison.}
Three objects from the preselected complexity-ranked set, with identical
per-row camera and framing across methods. Full five-object plates for
both backbones and the selection rule appear in \cref{app:failures}.}
\label{fig:qualitative}
\end{figure}

\paragraph{Qualitative results.}
\Cref{fig:qualitative} shows the corresponding geometry under identical
views: \METHOD retains the main shapes and visible fine structures, while
the compared outputs exhibit differing amounts of debris and local shape
change. Native-output and structural metrics complement these views.
Full plates for both backbones and additional rule-selected examples appear in \cref{app:failures}.

\subsection{Composing with Other Accelerations}
\label{sec:exp-composition}
\begin{table}[t]
\caption{\textbf{Composing \METHOD with other accelerations.}
(a) Classifier-free guidance removed in the accelerated stage, the
one-call-per-step structure of a CFG-distilled sampler; $F_{\rm nat}$ is
against that sampler's own output; timed on NVIDIA H200 (\cref{app:protocol}).
(b) TaylorSeer on TRELLIS.2, 50-object composition cohort; $^\dagger$speeds
from a repeated timing run, in which the original $1.407\times$ and
$1.528\times$ measured $1.43\times$ and $1.55\times$. All metrics:
\cref{tab:distill,tab:composition-full,tab:composition-ladder}.}
\label{tab:composition}
\centering\small
\setlength{\tabcolsep}{5pt}
\begin{tabularx}{.86\linewidth}{Xcc}
\toprule
(a) Single-call sampler & Direct3D-S2 & TRELLIS.2 \\
\midrule
\METHOD stage speedup, CFG on $\to$ single call & $1.37\times\to1.33\times$ & $1.29\times\to1.28\times$ \\
\METHOD $F_{\rm nat}$ on the single-call sampler & .976 & .934 \\
End-to-end: CFG removed $\to$ + \METHOD & $1.12\times\to1.16\times$ & $1.20\times\to\mathbf{1.40\times}$ \\
\bottomrule
\end{tabularx}

\medskip
\begin{tabularx}{.86\linewidth}{Xccc}
\toprule
(b) TaylorSeer, TRELLIS.2 & Speed$^\dagger$ & $F_{\rm nat}\uparrow$ & $D_A\downarrow$ \\
\midrule
$i{=}2$                             & $1.43\times$ & .926 & .044 \\
\rowcolor{oursrow}$i{=}2$ + \METHOD & $1.55\times$ & .828 & .080 \\
$i{=}3$                             & $1.58\times$ & .786 & .219 \\
\bottomrule
\end{tabularx}
\end{table}

\begin{figure}[!htbp]
\centering
\begin{minipage}{.72\linewidth}
\centering
\includegraphics[width=\linewidth,trim=0 480bp 0 440bp,clip]{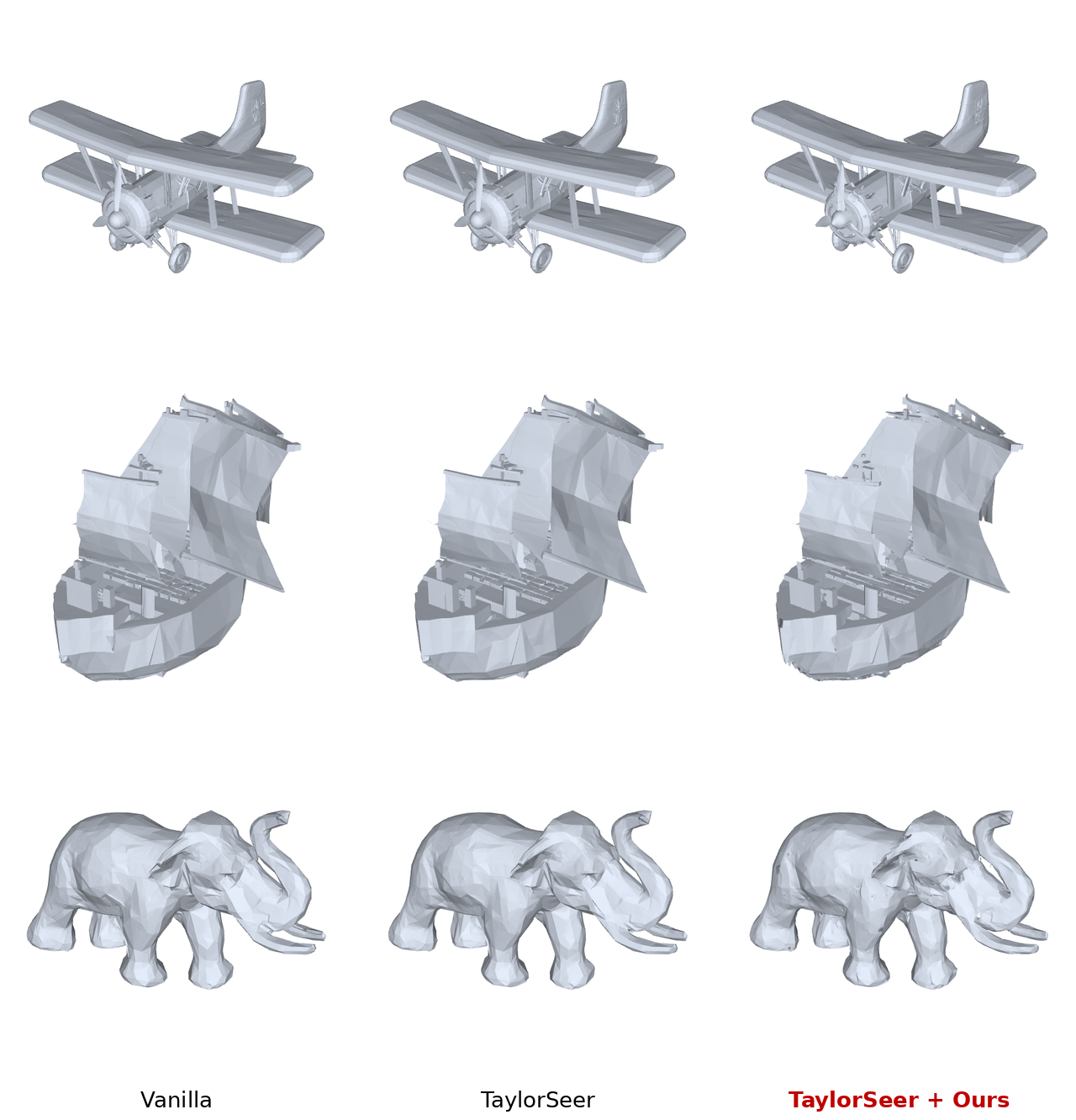}\par
\includegraphics[width=\linewidth,trim=0 125bp 0 925bp,clip]{figures/appendix_composition/plate_a.png}\par
\makebox[.333\linewidth]{\footnotesize\sffamily Native}%
\makebox[.333\linewidth]{\footnotesize\sffamily TaylorSeer}%
\makebox[.333\linewidth]{\footnotesize\sffamily\bfseries\color{red} TaylorSeer + Retire3D}\par
\end{minipage}
\caption{\textbf{Visual comparison for the composition in \cref{tab:composition}.}
Two selected objects from the 50-object cohort, with identical views and
framing across methods. Columns: native, TaylorSeer, and TaylorSeer plus
\METHOD.}
\label{fig:composition-main}
\end{figure}

\METHOD reduces the tokens inside each evaluation, whereas distillation and
step caches reduce the number of evaluations, so the two can be combined
(\cref{tab:composition}).

\paragraph{Distillation-style sampling.}
Removing classifier-free guidance in the accelerated stage gives the
one-call-per-step structure of a CFG-distilled sampler. On this sampler,
\METHOD keeps $97$--$99\%$ of its stage speedup and reaches
$F_{\rm nat}=.976$ and $.934$ against the sampler's own output. On TRELLIS.2,
removing guidance alone gives $1.20\times$ end-to-end, and adding \METHOD
raises it to $1.40\times$; in the accelerated stage of Direct3D-S2, the two
gains multiply from $1.99\times$ to $2.64\times$.

\paragraph{Step caching.}
We combine TaylorSeer \citep{taylorseer2025} at interval~2 with a
cache-aligned fixed retirement schedule on TRELLIS.2. On the same 50 timed
objects, speedup rises from $1.407\times$ to $1.528\times$, an incremental
$8.6\%$ (95\% CI $[7.2\%,9.9\%]$) at $7.4$\,GiB, trading fine fidelity for
speed ($F_{\rm nat}$ from $.926$ to $.828$; \cref{fig:composition-main}).
Reaching a similar speed by tightening the cache instead ($i{=}3$) gives
comparable visible damage and a much larger face-ratio deviation
($.219$ vs.\ $.080$), so the cost follows the higher speed. Executed FLOPs and local
damage are reported in \cref{app:quantitative}.

\subsection{What Governs Selective Evaluation?}
\label{sec:exp-ablation}
\begin{table}[t]
\centering\small
\renewcommand{\arraystretch}{1.08}
\caption{\textbf{Refresh ablation.}
Fifty held-out Direct3D-S2 objects; speedup $S$ uses four of them.
$D_A=|A_\times-1|$; $Q$: executed query fraction.
Full results: \cref{app:sweeps}.}
\label{tab:ablation-refresh}
\begin{tabularx}{.82\linewidth}{Xrrrrr}
\toprule
Variant & $F_{\rm nat}\uparrow$ & $C_\times\downarrow$ & $D_A\downarrow$ & $Q$ & $S\uparrow$ \\
\midrule
No extra refresh & .086 & 250.00 & 3.395 & .540 & 1.30 \\
Matched count, late refreshes & .609 & 17.03 & .333 & .788 & 1.12 \\
Matched count, uniform & .881 & 5.22 & .032 & .788 & 1.14 \\
\rowcolor{oursrow}Residual-triggered (reference) & .929 & 2.01 & .014 & .790 & 1.14 \\
\bottomrule
\end{tabularx}

\vspace{10pt}
\caption{\textbf{Retired-state ablation.}
Fifty held-out Direct3D-S2 objects in a separate, untimed sampler.
$D_A=|A_\times-1|$; $Q$: executed query fraction.
Compare scores within this table. Full results: \cref{app:sweeps}.}
\label{tab:ablation-state}
\begin{tabularx}{.82\linewidth}{Xrrrr}
\toprule
Variant & $F_{\rm nat}\uparrow$ & $C_\times\downarrow$ & $D_A\downarrow$ & $Q$ \\
\midrule
Update only at refresh & .522 & 22.21 & .204 & .642 \\
Frozen retired states & .446 & 6.36 & .063 & .642 \\
Full-depth K/V, frozen states & .458 & 3.15 & .047 & 1.000 \\
\rowcolor{oursrow}Embedding K/V + velocity hold & .869 & 4.94 & .033 & .642 \\
\bottomrule
\end{tabularx}
\end{table}

We separate the requirements of the sampling process from choices within
its implementation. The main ablation study uses fifty held-out objects
per backbone, with timing on four large objects.
\Cref{tab:ablation-refresh,tab:ablation-state} report the Direct3D-S2 ablations; complete
results, sample counts, and sampler differences appear in
\cref{app:sweeps}.

\paragraph{Refresh density and placement.}
Our refresh rule renews full-token evaluations when the monitored
prediction residual exceeds the threshold, alongside mandatory warm-up
and guidance-change evaluations (\cref{sec:method-refresh}).
On Direct3D-S2 (\cref{tab:ablation-refresh}), omitting discretionary refresh gives $F_{\rm nat}=.086$;
distributing the matched number of refreshes throughout sampling gives
$.881$, compared with $.609$ when concentrating them late.
Residual-triggered placement raises fidelity to $.929$ and reduces
$C_\times$ from $5.22$ to $2.01$, at nearly equal query cost and the same
rounded speedup ($1.14\times$). On TRELLIS.2, residual and matched uniform
schedules trade fidelity ($.869$ vs.\ $.893$) against component ratio
($25.62$ vs.\ $32.82$); every-two-step refresh reaches $.941$ with about
$6\%$ more queries and lower speedup ($1.28\times$ vs.\ $1.35\times$).
These comparisons assess the quality--cost effects of refresh frequency
and placement under the evaluated settings.

\paragraph{Maintaining the full state.}
In the separate Direct3D-S2 sampler of \cref{tab:ablation-state},
embedding-based K/V with per-step velocity holding reaches
$F_{\rm nat}=.869$, versus $.446$--$.522$ at the same query fraction when
retired context is supplied only at refresh steps. Full-depth K/V with frozen retired latents reaches
$.458$ at $Q=1$. These comparisons support the joint role of state
propagation and continued contextual participation; \cref{tab:partition}
isolates the context inside the main sampler on both backbones.

\begin{table}[t]
\caption{\textbf{Partition and context.}
Fifty held-out objects per backbone in the main sampler; the refresh rule is
fixed. The reference and random partitions execute identical queries; the
other rows execute fewer ($Q$ in \cref{tab:partition-full}). Random: mean of
three seeds.
$^*$Objects whose subsets are expressible: $\rho=.99$ on 42 TRELLIS.2 objects;
propagation-only on 32 per backbone; per-layer context on 49.
Full results and local-damage counts: \cref{app:sweeps}.}
\label{tab:partition}
\centering\small
\setlength{\tabcolsep}{5pt}
\begin{tabular}{l cc cc}
\toprule
& \multicolumn{2}{c}{Direct3D-S2} & \multicolumn{2}{c}{TRELLIS.2} \\
\cmidrule(lr){2-3}\cmidrule(lr){4-5}
Variant & $F_{\rm nat}\uparrow$ & $C_\times\downarrow$ & $F_{\rm nat}\uparrow$ & $C_\times\downarrow$ \\
\midrule
\rowcolor{oursrow}Reference (coarse-initialized, $\rho=.95$) & .929 & 2.01 & .869 & 25.6 \\
Random partition, $\rho=.95$             & .943 & 2.09 & .873 & 10.2 \\
Smaller active set, $\rho=.99^*$          & .953 & 1.43 & .898 & 8.75 \\
Propagation, probes and refresh only$^*$ & .938 & $\mathbf{1.13}$ & .893 & 3.29 \\
\midrule
Per-layer cached context$^*$             & $\mathbf{.955}$ & 1.18 & $\mathbf{.904}$ & $\mathbf{1.07}$ \\
\bottomrule
\end{tabular}
\end{table}

\paragraph{Robustness to the partition.}
Because every token keeps evolving and supplying context, fidelity does not
hinge on which tokens are active (\cref{tab:partition}). With the refresh
rule and executed queries fixed, random partitions of the same size match or
exceed the coarse-initialized reference on both backbones, and fidelity rises
further as the active set shrinks, with fewer executed queries: at
$\rho=.99$, Direct3D-S2 reaches
$F_{\rm nat}=.953$, and propagation, probes, and refreshes alone retain $.938$
and $.893$. The spatial redundancy is therefore exploited by retiring most
tokens while maintaining their state, rather than by a precise choice of the
few that remain active.

\paragraph{Context fidelity.}
Holding the partition, latent updates, and refresh rule fixed, we vary only
the context supplied by retired tokens. Replacing the rebuilt first-layer
embeddings with each layer's cached hidden state raises $F_{\rm nat}$ to
$.955$ and $.904$ and reduces $C_\times$ on TRELLIS.2 from $25.6$ to $1.07$;
severe local damage falls to one of 49 objects on each backbone. It also
triggers fewer refreshes, so it executes fewer queries
($Q=.758$ vs.\ $.790$ and $.671$ vs.\ $.707$). Contextual participation is most effective when the context is
faithful, which identifies context construction as the main lever for
further gains.

\FloatBarrier
\section{Conclusion}
\label{sec:conclusion}

We show that the fine stage of coarse-to-fine 3D generation is spatially
redundant, and introduce \METHOD to exploit this redundancy without
breaking the native geometry. Retired tokens keep evolving through
history-based propagation and stay in attention context, residual checks
schedule full reevaluations, and the complete latent is decoded natively.
On Direct3D-S2, \METHOD is the only spatial acceleration method that keeps
the native shape at matched speed: it reaches a native-geometry
fidelity of $.927$ versus $.634$ for backbone-adapted Fast3Dcache, with
severe local damage on 3 of 50 held-out objects versus 11--48 for the
spatial baselines. The framework is robust to how the partition is chosen,
and its gains compose with other accelerations: on a single-call sampler,
the structure of CFG-distilled models, it keeps $97$--$99\%$ of its stage
speedup and raises the end-to-end speedup of guidance removal on TRELLIS.2
from $1.20\times$ to $1.40\times$; combined with TaylorSeer it reaches
$1.528\times$ at a moderate cost in fine fidelity. Its end-to-end benefit grows with the
share of runtime spent in the fine stage, and faithful context for retired
tokens is the clearest direction for further gains.

\bibliographystyle{abbrvnat}
\bibliography{iclr2027_conference}

\clearpage
\appendix
\begingroup
\raggedbottom
\setlength{\textfloatsep}{12pt plus 2pt minus 2pt}
\setlength{\floatsep}{10pt plus 2pt minus 2pt}
\setlength{\intextsep}{10pt plus 2pt minus 2pt}
\makeatletter
\setlength{\@fptop}{0pt}
\setlength{\@fpsep}{10pt}
\setlength{\@fpbot}{0pt plus 1fil}
\makeatother
\section{Method and Implementation}
\label{app:implementation}
\label{app:adapters}

\subsection{Coarse-to-Fine Allocation Details}
\label{app:score-details}

The adapters form evaluation priorities from native coarse-stage outputs
and coordinate construction, before fine sampling. They mark sets without
deleting fine coordinates. Both use $(w_g,w_c,w_u)=(0.3,1,1)$ and
normalize each available nonnegative signal by
\[
 \bar X_i=\operatorname{clip}
 \left(\frac{X_i}{\max(q_{0.95}(X),10^{-12})},0,1\right).
\]
All terms enter \cref{eq:score} positively: variation and uncertainty favor
continued evaluation. Selection is token-wise (group size one, no halo).
Signal collection, mapping, and selection are charged to inference time.

\paragraph{Trajectory change.}
For coarse endpoint estimates $\hat x_{0,t}$, we accumulate
$\|\hat x_{0,t}-\hat x_{0,t-1}\|_2$, divide each step's values by their
token median (floored at $10^{-12}$), and average over observed steps.
The resulting $C$ is inherited through the coarse-to-fine map.
It measures endpoint-prediction change, not raw velocity magnitude.

\paragraph{Direct3D-S2 mapping and field signals.}
For fine token $c_i$ on the $128^3$ latent grid, its normalized center is
$x_i=2(8c_i+4)/1024-1$. Inverting the recorded native mesh-normalization
affine gives $x'_i=x_i/s-o$. We then use
$p_i=\operatorname{round}(512(x'_i+1)/2-0.5)$, clamped to $[0,511]^3$.
$C$ is looked up at parent token $\lfloor p_i/8\rfloor$; unmatched values
use the median of matched ones.
For the decoded coarse field $\phi$, $G_i$ averages $|\Delta\phi|$ over
the $3^3$ neighborhood of $p_i$. The discrete Laplacian sums second
differences along the three axes, with endpoint replication.
$U_i$ averages $\max(0,1-|\phi-0.509|/0.5)$ over the same neighborhood.
When computing $G$ and $U$, missing field values are replaced with
$0$ and $2$, respectively, before applying the corresponding operator.
An undefined value at the parent center assigns infinite demand,
prioritizing that coordinate for retention.

\paragraph{TRELLIS.2 mapping and field signals.}
Native decoder upsampling yields surface voxels $v$ on the coarse
$512^3$ grid. Each maps to fine token $\lfloor(v+0.5)L/512\rfloor$,
where $L$ is the latent-grid span selected by the native cascade.
The last subdivision block provides a logit $\ell$ for child octant
$d_x+2d_y+4d_z$ of parent $\lfloor v/2\rfloor$.
Voxel uncertainty is $\max(0,1-|\ell|/2)$; unmatched logits use zero
and hence maximal uncertainty. $C$ comes from parent
$\lfloor v/16\rfloor$. Both are averaged over voxels mapped to each fine
token. $G$ is the absolute discrete Laplacian of the fine-token density
field, whose value is the number of mapped surface voxels.
Masks and risk values are joined to sampler rows by coordinate, not
assumed row order. The geometry-derived assignment is also used for texture.

\subsection{State Maintenance and Refresh}

\paragraph{Current-state context.}
An unqueried retired row $i$ begins each sampling step with
$h^0_{k,i}=\operatorname{Embed}(z_{k,i})$.
It skips query-side attention and MLP updates within that forward.
Layer $\ell$ instead forms context from
\[
 (K^\ell_{k,i},V^\ell_{k,i})
 = (W^\ell_K,W^\ell_V)\operatorname{Mod}^\ell
   \bigl(\operatorname{Norm}^\ell(h^0_{k,i}),\tau_k\bigr),
\]
with native positional transforms and attention connectivity.
These current-timestep projections approximate full-depth features.
Across steps, velocity-based updates change $z_{k,i}$ and its next
embedding. This differs from freezing a latent or reusing its last
evaluated K/V tensors.

\paragraph{Probe and history bookkeeping.}
The probe budget is $\min(|\mathcal R|,\lceil0.01N\rceil)$.
Retired coordinates are ordered spatially within four rank strata of
coarse geometric/uncertainty risk; evenly spaced positions rotate with
the sampling step. Only actual evaluations update velocity histories.
The active monitor updates only at full refreshes.
After each full evaluation, the normalization floor becomes
$\max(10^{-6},0.05\,\operatorname{median}_i\|v_i\|_2)$ and is held
until the next refresh. Guidance-mode changes reset both histories.
Nonfinite predictions force full evaluation. A final-step rerun is
charged along with its discarded partial forward.

\paragraph{Core settings.}
The main comparison uses a fixed configuration: $\rho=.95$, first-order prediction, $\eta=.30$,
two initial full evaluations, and forced refresh at guidance changes.
Direct3D-S2 targets $512^3\!\to1024^3$ geometry; TRELLIS.2 targets
high-resolution geometry and texture.
The ablations vary its prediction order, retirement fraction, and refresh
schedule relative to this reference configuration.

\paragraph{Execution and fallback.}
FlashAttention is shared, and applicable query-subset methods receive
the same kernel. \METHOD uses aligned fine-stage MLP execution on
Direct3D-S2 and aligned projections on TRELLIS.2.
No other pipeline-level optimizations are enabled.
TRELLIS.2 blocks with fewer than 128 queried rows fall back to full
query computation. Three main-cohort objects (\texttt{fan\_008},
\texttt{knife\_043}, \texttt{saw\_012}) execute no retirement and remain
in the reported means.

\subsection{Composition and Baseline Adaptations}

TaylorSeer uses interval~2, first-order prediction, two warm-up
evaluations, and geometry and texture coverage.
The combined TaylorSeer--\METHOD configuration retains $\rho=.95$ but uses a
cache-aligned fixed schedule: full steps $\{0,1,3,7,11\}$ and candidate
subset steps $\{5,9\}$, subject to guidance-switch forcing.
This schedule replaces residual-triggered refresh in the composition experiment.

\begin{table}[ht]
\caption{\textbf{Configurations used in the comparisons.}
Baseline mechanisms are adapted to each backbone, with shared attention
implementations where applicable.}
\label{tab:transfer}
\centering\small
\begin{tabular}{p{0.22\linewidth}p{0.68\linewidth}}
\toprule
Method & Configuration and scope \\
\midrule
\METHOD\ (main) & Fixed partition, $\rho=.95$, first-order prediction,
event refresh with $\eta=.30$, probe fraction $.01$, two initial full
evaluations, forced refresh at guidance changes. \\
Fast3Dcache & Fine geometry on Direct3D-S2, high-resolution geometry and
texture on TRELLIS.2. The log-linear token-skipping schedule is used
without an additional cap from the final-phase skip ratio. \\
Fast-SAM3D & Transferred fine-stage acceleration, including the FFT spatial
term and paired earlier structure-stage caching; no claim to reproduce the
original layout and decoding pipeline. \\
RAS & Query fraction $.5$ after four initial full evaluations;
15 fine steps on Direct3D-S2 and 12 on TRELLIS.2. Full resets at steps
$\{6,11\}$ and $\{5,9\}$, respectively (zero-indexed). \\
TaylorSeer & TRELLIS.2 geometry and texture, interval~2, prediction order~1,
two warm-up evaluations; composition uses a cache-aligned fixed schedule. \\
\bottomrule
\end{tabular}
\end{table}

Baseline names denote mechanisms adapted to Direct3D-S2 and TRELLIS.2,
not measurements on the methods' original backbones.
Our Fast-SAM3D adaptation does not reproduce its layout generator or complete
native decoding pipeline. Stage coverage appears in \cref{tab:transfer}.

\FloatBarrier
\section{Evaluation Protocol}
\label{app:protocol}

\paragraph{Main comparison and input selection.}
The main comparison (\cref{tab:main}) uses one object from each of
100 Toys4K categories, canonical conditioning view \texttt{002}, and seed~0.
Categories are sampled uniformly with selection seed~0; within a category,
the object nearest its median aesthetic score is selected, with hash-based
tie breaking. This measures category coverage, not photographic-input
generalization. The main evaluation cohort partially overlaps with
development; the ablation cohort is held out. Frozen input records contain image,
ground-truth, and camera hashes, while task manifests identify configurations.

\paragraph{Composition cohort.}
The cache-composition study (\cref{tab:composition}) uses a fixed set of
50 objects: the planned
20 timing objects, five additional main-figure objects, and 25 additions
stratified by Direct3D-S2 latent size. The aggregate report also includes
the diagnostic object \texttt{airplane\_024}; we exclude that extra record
from all main composition quality means, consistently with the frozen
50-object set.
Standalone \METHOD\ fidelity is re-aggregated from the main comparison on these same
50 objects; standalone speed and memory are not re-measured on this cohort.

\paragraph{Timing and memory.}
Quality and timing runs are separate. The main and composition timing
protocol uses one L40S per job, one warm-up per configuration, three formal
repeats in a fixed-seed balanced shuffle, and native brackets before the
first call and after every fourth call. Each speed ratio uses the mean of
the neighboring native brackets on the same device/job. The median paired
ratio is taken within each object, followed by a geometric mean across
objects. Thus speed is not a ratio of independently averaged latencies.
The end-to-end pipeline call includes conditioning, sampling, and native
decoding/postprocessing; model loading and saving output files are outside
the boundary. Retirement, prediction, probes, refreshes, and retained K/V
work are charged to the method. Reported memory is the object-average of
each run's maximum allocated GPU memory over instrumented segments, not
the maximum over the whole dataset. Stage profiling is separate from the
end-to-end clock.

\paragraph{Executed query accounting.}
For actual forward $f$, let $Q_f$ count evaluated token queries, counting
CFG branches separately. Across all diffusion stages combined,
\[
R_Q=1-\frac{\sum_{f\in\mathrm{method}}Q_f}
                 {\sum_{f\in\mathrm{native}}Q_f}.
\]
The numerator includes full refreshes, probes, and discarded partial
forwards before a final rerun. Stage widths, token counts, and retained K/V
work prevent interpreting this as whole-pipeline FLOPs.
For the composition, we separately count projection FLOPs from
executed linear-layer shapes and attention FLOPs from observed attention
calls; these are not complete whole-pipeline FLOPs.
Diagnostic shadow evaluations use separately identified runs.

\paragraph{Statistics and missing outcomes.}
Scalar quality scores are arithmetic means; component and face ratios are
geometric means. The main study attempts 100 objects per configuration.
Available metric counts are 100 for \METHOD, Fast3Dcache, and Fast-SAM3D
on each backbone; native has 99 on Direct3D-S2 and 98 on TRELLIS.2,
and RAS has 98 on each. RAS generation failed with OOM on
\texttt{toaster\_007} (Direct3D-S2) and \texttt{ball\_002} (TRELLIS.2);
the records also report background GPU occupancy, so these do not establish
an isolated-device memory limit. Additional missing metric entries are
\texttt{hamburger\_012} for Direct3D-S2 RAS and \texttt{sandwich\_011} for
TRELLIS.2 RAS. Native metrics are missing for \texttt{toaster\_007} on
Direct3D-S2 and \texttt{ball\_002}, \texttt{sandwich\_011} on TRELLIS.2.
Missing metrics are not imputed; displayed means therefore need not have
identical object denominators.

The planned 20-object timing cohort provides 18 recorded object ratios per
method on Direct3D-S2 and 19 on TRELLIS.2. The main speed aggregates exclude
drift-flagged ratios: \texttt{elephant\_010} for each Direct3D-S2 method and
\texttt{saw\_012} for TRELLIS.2 RAS. Hence the displayed speeds use 17
objects on Direct3D-S2, 18 for TRELLIS.2 RAS, and 19 for the other
TRELLIS.2 methods. The composition report instead retains all
50 paired timing objects; its 95\% interval uses 10,000 paired bootstrap
resamples with the object as unit and seed~2500. Two \texttt{pencil\_037}
cells have native-bracket drift above 5\%; they remain in the reported
estimate. Excluding that object changes the incremental speed gain from
8.62\% to 8.48\%. The run report additionally flags
the composed configuration on \texttt{guitar\_001} as unsuitable for an
individual-object speed claim.

\paragraph{Figure~\ref{fig:backbone-cost} profiling pilot.}
The stage-time analysis uses Toys4K objects \texttt{airplane\_010},
\texttt{elephant\_010}, and \texttt{stove\_009}, view \texttt{001}, and seed~2.
The supplied stage summaries contain three repeated runs per object and
backbone at native target resolutions (Direct3D-S2 $1024^3$; TRELLIS.2
$1536^3$).  We average each stage's object-level means with equal weight and
sum all native stages to obtain mean total latency.  Shares divide aggregate
stage time by aggregate total time; high/low ratios divide the corresponding
aggregate stage times.  Native totals include conditioning, support
construction, decoding, and configured refinement or texture generation.
The figure displays means only: repeats measure runtime variability, not
additional independent objects.  GPU and warm-up details are absent from
the supplied summaries, so hardware equivalence is unverified and no
cross-backbone speed ranking is claimed.

\paragraph{Speed-matched budgets.}
\Cref{tab:matched,tab:matched-full} compare spatial baselines at budgets
adjusted toward \METHOD's speed on the fifty held-out objects of the
ablation study (each object's own conditioning view, seed~0). Fast3Dcache
scales its phase-2 anchor count and aggressive-phase ratio by
$\{1, .75, .5, .25, .125\}$; RAS uses sample ratios $\{.5,.35,.25\}$;
Fast-SAM3D uses carve ratios $\{.9,.7,.5\}$. The first value of each ladder
is the published setting of \cref{tab:main}. Speeds come from the woven
protocol above on twelve held-out objects spanning the latent-size range;
$F_{\rm nat}$ at a target speed is interpolated linearly between the two
nearest budgets, and the 95\% interval of a paired difference uses 10,000
object-level bootstrap resamples.

\paragraph{Distillation-style samplers.}
For \cref{tab:distill}, classifier-free guidance is switched off in the
accelerated stage only (Direct3D-S2 \texttt{sparse1024}; TRELLIS.2 shape
stage; the released TRELLIS.2 texture stage already runs without guidance),
so each step makes one network call, the call structure of a CFG-distilled
sampler. All other settings and \METHOD's parameters are unchanged, and
fidelity is measured against the native output of the same sampler. These
runs were timed on NVIDIA H200; every reported ratio compares arms timed in
the same jobs.

\paragraph{Cohorts.}
\label{app:reproducibility}
The main comparison, composition, and mechanism diagnostics use distinct
cohorts and configurations (\cref{app:protocol,app:implementation,app:sweeps}).
The full ablation matrix, available sample counts, and separate
random-allocation control appear in \cref{app:sweeps}.
Across-object fidelity distributions are retained in the
accompanying supplementary data. Qualitative selection is described in \cref{app:failures}.

\paragraph{Revision experiments.}
The speed-matched ladders, partition and context
controls, local-damage measurement, and rule-selected examples use the
fifty held-out objects of the ablation study; the main-table holding row uses
the 100-object main comparison. Analysis choices for these experiments,
including the local-damage thresholds and the object-selection rule, were
fixed before their results were read. Timing for the distillation-style
samplers (\cref{tab:distill}) was run on NVIDIA H200 and is reported only as
ratios within the same jobs. Objects whose query subsets cannot be expressed
at a setting are excluded rather than counted and are listed with each table.
The per-layer context variant (\cref{tab:partition,tab:partition-full}) is an
analysis of the context choice, identified on the held-out cohort; the main
comparison keeps the configuration of \cref{sec:exp-setup}.

\subsection{Quality and Structural Metrics}
\label{app:metrics}

\paragraph{Two distinct references.}
GT-based CD and $F@0.05$ assess reconstruction under a declared unit-cube
normalization and ICP protocol, with 10,000 surface samples.
CD is the average of two unsquared nearest-neighbor mean distances;
F-score uses a 0--100 scale. Fine fidelity uses point-to-triangle distances
against the paired full-generation mesh, one million samples, and a
one-fine-voxel threshold in fixed coordinates, without independent rescaling
or ICP. It measures acceleration damage, not whether full generation
recovered the true object.

\paragraph{Structure and appearance.}
Face counts, components, and largest-component fraction describe structural
changes alongside surface fidelity. Geometry renders in \cref{app:failures}
show preserved structures and local losses under a shared display protocol.
This is a geometry evaluation with qualitative inspection, not a texture
benchmark or blinded human-preference study.

\paragraph{Local structural damage.}
Component counts do not localize damage, so we also measure it directly
against the paired native mesh, with definitions fixed before measurement.
\emph{Surface damage}: we sample points on the native surface ($10^6$ on
Direct3D-S2, $3\times10^6$ on TRELLIS.2, seed 2500), mark those farther than
the $F_{\rm nat}$ tolerance from the output, link marked points within twice
that tolerance, and report the largest connected region as a share of the
surface; extra surface is measured symmetrically from the output. The sample
counts were set by a calibration in which a removed contiguous patch of
2--20\% of the surface is recovered to within 10\%. \emph{Visible damage}:
we render native and output meshes under four fixed views (elevation $25^\circ$,
azimuths $35^\circ$, $125^\circ$, $215^\circ$, $305^\circ$; orthographic,
$512$\,px, framed on the native mesh), mark pixels whose silhouettes disagree
or whose normals differ by more than $30^\circ$, and report the largest
8-connected region as a share of the native silhouette, maximized over views.
An object is \emph{severe} if either region exceeds $2\%$.

\paragraph{Oracle scope.}
Figure~\ref{fig:teaser}'s oracle uses fine results to rank coarse
substitutions. It diagnoses spatial heterogeneity, rather than validating
the deployed G/C/U prior or measuring query/FLOPs reduction.

\FloatBarrier
\section{Additional Quantitative Results}
\label{app:quantitative}

\begin{table}[!htbp]
\caption{\textbf{Composition with TaylorSeer on TRELLIS.2, all metrics.}
We evaluate quality and efficiency on 50 Toys4K objects.
$^\dagger$Speed and memory are reused from \cref{tab:main}.}
\label{tab:composition-full}
\centering\small
\setlength{\tabcolsep}{4pt}
\begin{tabular}{l ccc ccc cc}
\toprule
& \multicolumn{3}{c}{Comparability} & \multicolumn{3}{c}{Fidelity to vanilla}
& \multicolumn{2}{c}{Cost} \\
\cmidrule(lr){2-4}\cmidrule(lr){5-7}\cmidrule(lr){8-9}
Method & CD$\downarrow$ & $F_{.05}\uparrow$ & vIoU$\uparrow$
& $F_{\rm nat}\uparrow$ & $C_\times\downarrow$ & $A_\times\!\to\!1$
& Speed$\uparrow$ & Mem\,(GiB)$\downarrow$ \\
\midrule
vanilla                  & .0975 & 35.29 & .181 & 1.000 & 1.00 & 1.000 & $1.000\times$ & 7.4 \\
TaylorSeer ($i{=}2$)     & .0980 & 34.85 & .176 & $\mathbf{.926}$ & $\mathbf{1.02}$ & 1.022 & $1.407\times$ & 7.5 \\
\METHOD\ alone$^\dagger$ & ---   & ---   & ---  & .887 & 24.01 & .958 & $1.225\times$ & 7.4 \\
\rowcolor{oursrow}TaylorSeer $+$ \METHOD & .1014 & 33.53 & .160 & .828 & 10.26 & $\mathbf{1.021}$ & $\mathbf{1.528\times}$ & $\mathbf{7.4}$ \\
\bottomrule
\end{tabular}
\end{table}

\paragraph{Executed computation in the composition.}
On the 50-object cohort, adding \METHOD to interval-2 TaylorSeer reduces
executed projection FLOPs by a further $8.6\%$ and attention FLOPs by
$19.5\%$. The accelerated-stage query budget falls from $57.1\%$ to
$49.0\%$ of native. These counts corroborate reduced work, but do not
include every pipeline operation and are not whole-pipeline FLOPs.
End-to-end speedup rises from $1.407\times$ to $1.528\times$;
the incremental ratio is $1.086$ (95\% CI $[1.072,1.099]$).
Standalone \METHOD speed and memory in \cref{tab:composition-full} are reused
from the main-table timing cohort; fidelity is re-aggregated on these
same 50 objects.

\paragraph{Structural interpretation.}
For the composition, the median largest component contains $99.5\%$
of the surface, versus $100.0\%$ for TaylorSeer.

\paragraph{Runtime scope.}
The pilot in \cref{fig:backbone-cost} measures high-resolution geometry
DiT times $2.39\times$ and $9.48\times$ their low-resolution counterparts
on Direct3D-S2 and TRELLIS.2. These are native stage ratios, not speedups.
A separate composition cost model gives a $2.14\times$ ceiling under
assumptions that the accelerated stage occupies $70.2\%$ of runtime
and $76\%$ of its cost is removable. This is neither a measured speedup
nor the limit from eliminating the entire stage.

\paragraph{Stage speedup and object size.}
On the timing cohort, the accelerated stage runs $1.29\times$ faster on
Direct3D-S2 and $1.32\times$ on TRELLIS.2, while all other stages change
by under $1\%$; the stage share predicts the end-to-end speedup within
$.01$ ($1.060\times$ vs.\ $1.062\times$; $1.216\times$ vs.\ $1.225\times$).
The released TRELLIS.2 texture stage, which runs without classifier-free
guidance, is accelerated as much as the guided shape stage
($1.319\times$ vs.\ $1.318\times$). End-to-end speedup grows with object
size: $1.00$, $1.07$, and $1.10\times$ on Direct3D-S2 and $1.09$, $1.28$,
and $1.30\times$ on TRELLIS.2 for small, medium, and large objects
($r=.96$ with log token count on both backbones).

\begin{table}[!htbp]
\caption{\textbf{Spatial baselines at all budgets.}
Fifty held-out objects per backbone; speed on twelve of them. The first
budget of each method is the published one. Severe: objects whose visible
local damage exceeds $2\%$ (\cref{app:metrics}); measured for \METHOD, the
published budgets, and the Fast3Dcache budget nearest our speed.
$^\dagger$48--49 objects with complete outputs.}
\label{tab:matched-full}
\centering\footnotesize
\setlength{\tabcolsep}{3.2pt}
\begin{tabular}{l ccccc ccccc}
\toprule
& \multicolumn{5}{c}{Direct3D-S2} & \multicolumn{5}{c}{TRELLIS.2} \\
\cmidrule(lr){2-6}\cmidrule(lr){7-11}
Method (budget) & $F_{\rm nat}\uparrow$ & $C_\times\downarrow$ & Speed & Mem & Severe
                & $F_{\rm nat}\uparrow$ & $C_\times\downarrow$ & Speed & Mem & Severe \\
\midrule
\rowcolor{oursrow}\METHOD & $\mathbf{.929}$ & $\mathbf{2.01}$ & $1.078\times$ & 20.5 & $\mathbf{3}$ & .869 & 25.6 & $1.200\times$ & 6.8 & 7 \\
Fast3Dcache ($\times1$)     & .630 & 40.7 & $1.108\times$ & 20.6 & 39 & .742 & 134.4 & $1.409\times$ & 5.3 & 43 \\
Fast3Dcache ($\times.75$)   & .662 & 29.1 & $1.102\times$ & 20.6 & -- & .760 & 98.9 & $1.390\times$ & 5.7 & -- \\
Fast3Dcache ($\times.5$)    & .720 & 18.6 & $1.095\times$ & 20.6 & -- & .802 & 62.5 & $1.378\times$ & 6.0 & -- \\
Fast3Dcache ($\times.25$)   & .791 & 8.86 & $1.100\times$ & 20.6 & -- & .839 & 38.4 & $1.350\times$ & 6.5 & -- \\
Fast3Dcache ($\times.125$)  & .841 & 5.34 & $1.085\times$ & 20.5 & 11 & .882 & 16.4 & $1.341\times$ & 6.8 & 8 \\
RAS ($.5$)$^\dagger$        & .281 & 167.2 & $1.048\times$ & 24.8 & 48 & .976 & 1.86 & $1.084\times$ & 11.8 & 0 \\
RAS ($.35$)$^\dagger$       & .383 & 78.9 & $1.073\times$ & 24.9 & -- & .975 & 1.90 & $1.133\times$ & 12.0 & -- \\
RAS ($.25$)$^\dagger$       & .485 & 51.4 & $1.091\times$ & 24.9 & -- & .974 & 2.05 & $1.153\times$ & 11.9 & -- \\
Fast-SAM3D ($.9$)           & .216 & 27.9 & $1.189\times$ & 20.5 & 48 & .099 & 72.3 & $1.641\times$ & 6.2 & 50 \\
Fast-SAM3D ($.7$)           & .175 & 84.2 & $1.141\times$ & 20.5 & -- & .089 & 136.2 & $1.563\times$ & 5.4 & -- \\
Fast-SAM3D ($.5$)           & .159 & 99.7 & $1.093\times$ & 20.5 & -- & .082 & 132.5 & $1.436\times$ & 5.4 & -- \\
\bottomrule
\end{tabular}
\end{table}

\begin{figure}[!htbp]
\centering
\includegraphics[width=\linewidth]{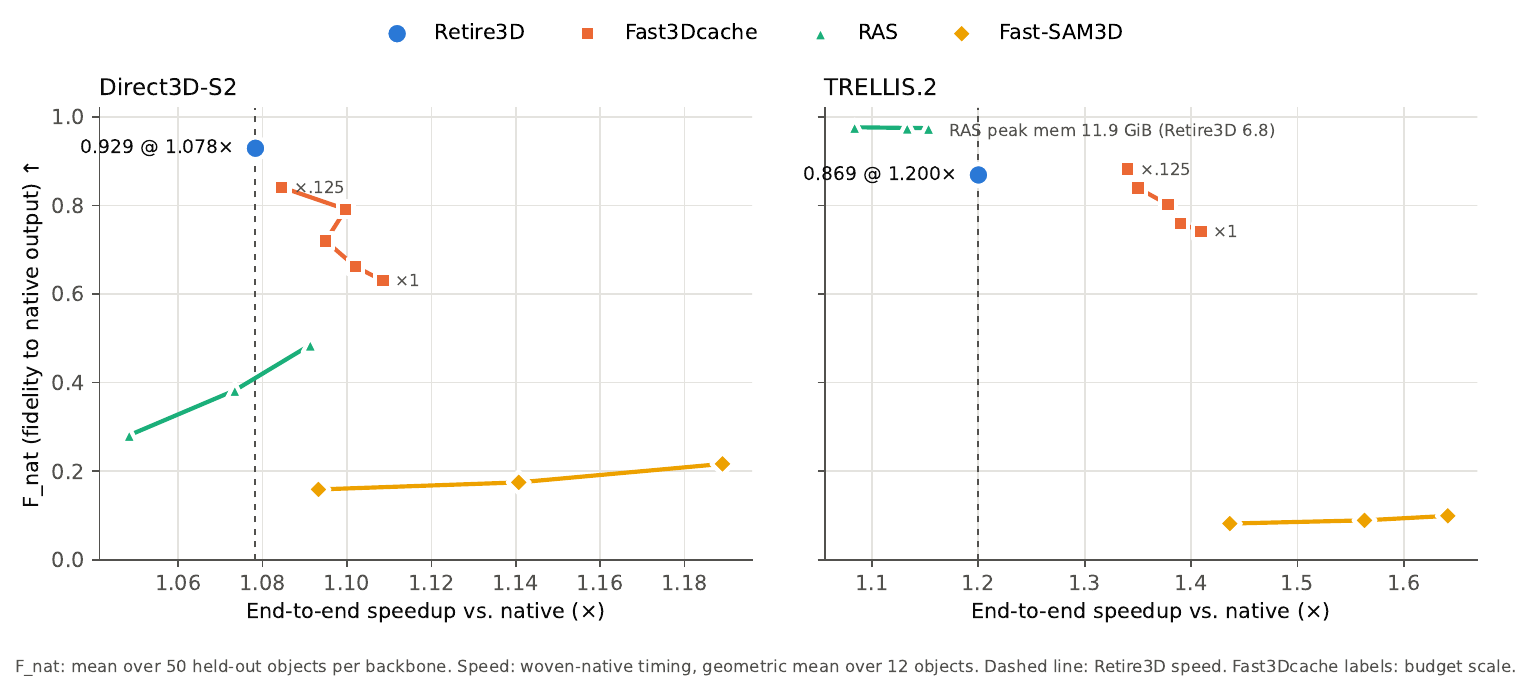}
\caption{\textbf{Speed and native fidelity of spatial methods across budgets}
(\cref{tab:matched-full}). The dashed line marks \METHOD's speed.}
\label{fig:speed-fnat}
\end{figure}

\begin{table}[!htbp]
\caption{\textbf{Composition versus a tighter cache} (TRELLIS.2, 50-object
composition cohort, repeated timing run). Severe: visible local damage above
$2\%$; medians are shares of the silhouette (visible) or surface (extra).}
\label{tab:composition-ladder}
\centering\footnotesize
\setlength{\tabcolsep}{4pt}
\begin{tabular}{l cccc ccc}
\toprule
& & & & & \multicolumn{3}{c}{Local damage} \\
\cmidrule(lr){6-8}
Method & Speed & $F_{\rm nat}\uparrow$ & $C_\times\downarrow$ & $D_A\downarrow$
       & Severe$\downarrow$ & Median visible$\downarrow$ & Median extra$\downarrow$ \\
\midrule
TaylorSeer ($i{=}2$)                 & $1.43\times$ & .926 & 1.02 & .044 & 4  & 0.16\% & 0.18\% \\
\rowcolor{oursrow}TaylorSeer $+$ \METHOD & $1.55\times$ & .828 & 10.3 & .080 & 15 & 1.00\% & 0.45\% \\
TaylorSeer ($i{=}3$)                 & $1.58\times$ & .786 & 2.12 & .219 & 11 & 0.67\% & 0.79\% \\
TaylorSeer ($i{=}4$)                 & $1.71\times$ & .649 & 6.97 & .455 & 17 & 1.34\% & 2.95\% \\
\bottomrule
\end{tabular}
\end{table}

\begin{table}[!htbp]
\caption{\textbf{Distillation-style samplers} (\cref{app:protocol}).
Fifty held-out objects for fidelity, twelve for speed; NVIDIA H200, all ratios
within the same jobs. Stage: the accelerated stage. Fidelity is measured
against the native output of the same sampler.}
\label{tab:distill}
\centering\footnotesize
\setlength{\tabcolsep}{4pt}
\begin{tabular}{l cc cc}
\toprule
& \multicolumn{2}{c}{Direct3D-S2} & \multicolumn{2}{c}{TRELLIS.2} \\
\cmidrule(lr){2-3}\cmidrule(lr){4-5}
& Released & Single call & Released & Single call \\
\midrule
\METHOD stage speedup              & $1.37\times$ & $1.33\times$ & $1.29\times$ & $1.28\times$ \\
\METHOD end-to-end speedup         & $1.06\times$ & $1.03\times$ & $1.18\times$ & $1.17\times$ \\
\METHOD $F_{\rm nat}$              & --           & .976         & --           & .934 \\
Stage: removing CFG alone          & --           & $1.99\times$ & --           & $1.34\times$ \\
Stage: removing CFG $+$ \METHOD    & --           & $\mathbf{2.64\times}$ & -- & $\mathbf{1.71\times}$ \\
End-to-end: removing CFG $+$ \METHOD & --         & $1.16\times$ & --           & $1.40\times$ \\
\bottomrule
\end{tabular}
\end{table}

\begin{table}[!htbp]
\caption{\textbf{Local structural damage} (\cref{app:metrics}). Counts of
objects with severe visible or surface damage, and the median visible damage.
Spatial baselines are measured at their published budgets and, for Fast3Dcache,
also at the budget nearest our speed.}
\label{tab:damage}
\centering\footnotesize
\setlength{\tabcolsep}{3.5pt}
\begin{tabular}{l ccc ccc}
\toprule
& \multicolumn{3}{c}{Direct3D-S2} & \multicolumn{3}{c}{TRELLIS.2} \\
\cmidrule(lr){2-4}\cmidrule(lr){5-7}
& Visible & Surface & Median & Visible & Surface & Median \\
\midrule
\multicolumn{7}{l}{\textit{Fifty held-out objects}}\\
\rowcolor{oursrow}\METHOD          & $\mathbf{3}$ & $\mathbf{2}$ & $\mathbf{0.22\%}$ & 7  & 18 & 0.87\% \\
Fast3Dcache (nearest)              & 11 & 19 & 0.79\% & 8  & 19 & 0.79\% \\
Fast3Dcache (published)            & 39 & 31 & 4.46\% & 43 & 43 & 4.83\% \\
Fast-SAM3D (published)             & 48 & 40 & 8.41\% & 50 & 47 & 34.5\% \\
RAS (published)$^\dagger$          & 48 & 36 & 47.5\% & 0  & 0  & 0.10\% \\
\METHOD, per-layer context$^\ddagger$ & 1 & 0 & 0.09\% & 1 & 10 & 0.24\% \\
\midrule
\multicolumn{7}{l}{\textit{Main comparison, 100 objects}}\\
\rowcolor{oursrow}\METHOD          & 7 & 10 & 0.20\% & 18 & 39 & 0.88\% \\
\METHOD\ + holding                 & 6 & 11 & 0.20\% & 18 & 28 & 0.76\% \\
\bottomrule
\end{tabular}
\par\smallskip\raggedright\footnotesize
$^\dagger$48 Direct3D-S2 objects. $^\ddagger$49 objects; see \cref{tab:partition}.
\end{table}

\paragraph{Spatial baselines at all budgets.}
\Cref{tab:matched-full} and \cref{fig:speed-fnat} extend \cref{tab:matched}
to every budget and both backbones. On Direct3D-S2, every budget of every
spatial baseline reaches lower native fidelity than \METHOD, including
budgets faster than ours. On TRELLIS.2 the comparison depends on the memory
budget: RAS uses about $1.75\times$ the memory of \METHOD.

\paragraph{Composition versus a tighter cache.}
At nearly equal speed (\cref{tab:composition-ladder}), composing TaylorSeer
with \METHOD keeps the face ratio close to one ($D_A=.080$ vs.\ $.219$ for
$i{=}3$) and adds less extra surface (paired difference $-3.6$ points,
95\% CI $[-6.6,-1.1]$); visible damage is comparable ($-0.1$ points,
$[-1.3,0.9]$).

\paragraph{Distillation-style samplers.}
On a single-call sampler, \METHOD keeps $97$--$99\%$ of its stage speedup
and reaches $F_{\rm nat}=.976$ and $.934$; the stage gains of removing CFG
and of \METHOD multiply to $2.64\times$ and $1.71\times$
(\cref{tab:distill}).

\paragraph{Local structural damage.}
\Cref{tab:damage} reports the direct measurement of \cref{app:metrics}.
Connectivity criteria and visible damage flag largely different objects: on
the TRELLIS.2 main cohort, 22 and 18 objects respectively, with 6 in common.
The direct measure is therefore used to compare methods.

\FloatBarrier
\section{Complete Ablations}
\label{app:sweeps}

\paragraph{Cohort and aggregation.}
The ablation study evaluates the same fifty held-out objects per backbone,
separate from the 100-object main comparison. Quality covers the available
objects for each arm; exceptions are listed in \cref{app:targets}.
Timing uses four preselected large objects from this set, where fine-stage
computation occupies a larger share of runtime. These diagnostic speedups
are therefore reported separately from the category-level main comparison.

\Cref{tab:ablation} reports arithmetic means for $F_{\rm nat}$ and
$|A_\times-1|$, geometric means for $C_\times$, and arithmetic means of
per-object query fractions $Q$. Unlike \cref{tab:main,tab:composition-full},
the face column is absolute deviation from one, not the face ratio.
$S$ uses paired native brackets, within-object medians, and across-object
geometric means. Across the 86 timed object--configuration pairs, maximum bracket drift was
$1.97\%$; none reached the $5\%$ exclusion threshold.

\begin{table}[!htbp]
\caption{\textbf{Complete ablations on fifty held-out objects per backbone.}
$D_A$: mean absolute face-ratio deviation $|A_\times-1|$;
$Q$: executed query fraction over all fifty; $S$: end-to-end speedup, measured
on four of them (\cref{app:sweeps}). Panel (b) uses a separate sampler;
compare scores within each panel. $^\dagger$An object is missing in quality
or timing; counts and unavailable configurations are explained in \cref{app:targets}.}
\label{tab:ablation}
\centering\footnotesize
\setlength{\tabcolsep}{2.4pt}
\begin{tabular}{l ccccc ccccc}
\toprule
& \multicolumn{5}{c}{Direct3D-S2} & \multicolumn{5}{c}{TRELLIS.2} \\
\cmidrule(lr){2-6}\cmidrule(lr){7-11}
Variant & $F_{\rm nat}\uparrow$ & $C_\times\downarrow$ & $D_A\downarrow$ & $Q$ & $S\uparrow$
        & $F_{\rm nat}\uparrow$ & $C_\times\downarrow$ & $D_A\downarrow$ & $Q$ & $S\uparrow$ \\
\midrule
\multicolumn{11}{l}{\textbf{(a) Refresh --- density, then placement at a matched count}}\\
no refresh$^{\dagger}$ & 0.086 & 250.00 & 3.395 & 0.540 & 1.30 & 0.329 & 229.78 & 1.515 & 0.463 & 1.81 \\
every 4 steps & 0.610 & 19.82 & 0.199 & 0.646 & 1.25 & 0.659 & 50.29 & 0.204 & 0.581 & 1.58 \\
every 3 steps & 0.782 & 9.29 & 0.077 & 0.682 & 1.23 & 0.806 & 39.01 & 0.045 & 0.602 & 1.55 \\
every 2 steps & 0.881 & 5.22 & 0.032 & 0.788 & 1.14 & 0.941 & 9.74 & 0.046 & 0.749 & 1.28 \\
matched count, late refreshes$^{\dagger}$ & 0.609 & 17.03 & 0.333 & 0.788 & 1.12 & 0.425 & 61.84 & 1.183 & 0.689 & 1.37 \\
matched count, uniform & 0.881 & 5.22 & 0.032 & 0.788 & 1.14 & 0.893 & 32.82 & 0.040 & 0.707 & 1.35 \\
\rowcolor{oursrow}residual-triggered (reference) & 0.929 & 2.01 & 0.014 & 0.790 & 1.14 & 0.869 & 25.62 & 0.061 & 0.707 & 1.35 \\
\midrule
\multicolumn{11}{l}{\textbf{(b) Retired-state maintenance --- separate sampler}}\\
Update only at refresh & 0.522 & 22.21 & 0.204 & 0.642 & -- & -- & -- & -- & -- & -- \\
Frozen retired states & 0.446 & 6.36 & 0.063 & 0.642 & -- & -- & -- & -- & -- & -- \\
Full-depth K/V, frozen states & 0.458 & 3.15 & 0.047 & 1.000 & -- & -- & -- & -- & -- & -- \\
\rowcolor{oursrow}Embedding K/V + velocity hold$^{\dagger}$ & 0.869 & 4.94 & 0.033 & 0.642 & -- & 0.782 & 13.67 & 0.112 & 0.454 & -- \\
\midrule
\multicolumn{11}{l}{\textbf{(c) Advancing a retired token}}\\
zeroth-order hold & 0.939 & 1.93 & 0.011 & 0.790 & 1.14 & 0.917 & 24.26 & 0.077 & 0.707 & 1.35 \\
\rowcolor{oursrow}first-order (reference) & 0.929 & 2.01 & 0.014 & 0.790 & 1.14 & 0.869 & 25.62 & 0.061 & 0.707 & 1.35 \\
\midrule
\multicolumn{11}{l}{\textbf{(d) Retirement rate $\rho$}}\\
$\rho=0.80$ & 0.829 & 4.93 & 0.069 & 0.830 & 1.10 & 0.789 & 118.16 & 0.222 & 0.744 & 1.30 \\
$\rho=0.90$ & 0.890 & 2.97 & 0.033 & 0.803 & 1.13 & 0.847 & 50.34 & 0.117 & 0.716 & 1.32 \\
\rowcolor{oursrow}$\rho=0.95$ (reference) & 0.929 & 2.01 & 0.014 & 0.790 & 1.14 & 0.869 & 25.62 & 0.061 & 0.707 & 1.35 \\
$\rho=0.99$$^{\dagger}$ & 0.953 & 1.43 & 0.008 & 0.779 & 1.14 & 0.898 & 8.75 & 0.017 & 0.681 & 1.36 \\
\bottomrule
\end{tabular}
\end{table}

\paragraph{Controlled comparisons.}
Within a block, objects, views, seeds, and other configuration fields
are fixed. Recorded masks at equal $\rho$ were audited for equality.
The ablation reference uses the same numerical settings as the main
comparison, with additional checks of the selected token sets.
Panel~(b) uses a separate sampler that exposes alternative retired-state
treatments; its absolute scores are compared only within that panel.
These interventions change state handling and contextual participation
together; panel~(f) of \cref{tab:partition-full} varies the context alone
in the main sampler.

\paragraph{Retired-state variants.}
\emph{Update only at refresh} advances retired latents only at full refreshes
during sampling and excludes them from attention context between refreshes.
\emph{Frozen retired states} keeps those latents fixed after retirement,
also supplying their context only at refreshes.
\emph{Full-depth K/V, frozen states} keeps the latents fixed but processes
their hidden features through every transformer layer at every step.
\emph{Embedding K/V + velocity hold} instead advances retired latents at
every step with their last evaluated velocity, supplying K/V from their
current embeddings between full refreshes.

\paragraph{Refresh settings.}
Residual-triggered runs use $\eta=.30$ and the update rule in
\cref{sec:method-refresh}. All schedules retain the initial full evaluations
and guidance-change forcing, including the no-discretionary-refresh
control. After a guidance switch, a full step can use one branch rather
than two; we therefore report executed query fractions alongside refresh
frequency comparisons.

\paragraph{Interpreting the operating points.}
We retain $\rho=.95$ as the fixed reference used in the main comparison,
rather than treating it as the optimum of the retirement-rate sweep.
Refresh placement and the joint treatment of retired states explain the
largest contrasts in \cref{tab:ablation}. Prediction order and retirement
fraction further adjust this balance: velocity holding improves native
fidelity on both backbones, here and on the 100-object main comparison
(\cref{tab:main}), at the same queries and speed.
At $\rho=.99$, Direct3D-S2 improves all three quality metrics with fewer
queries. TRELLIS.2 quality at that rate is conditional on the 42 objects
with expressible subsets; its query mean includes all fifty, including
dense fallbacks. As $\rho$ approaches one, fewer active queries remain
between full evaluations, connecting spatial retirement to temporal reuse;
retired probes still contribute fresh queries.

\begin{table}[!htbp]
\caption{\textbf{Partition and context controls in the main sampler.}
Fifty held-out objects per backbone; refresh rule fixed. Executed queries are
identical between the reference and the random partitions (verified per
object); the other rows execute fewer queries ($Q$). Severe: visible
local damage above $2\%$ (\cref{app:metrics}); -- not measured.
$^a$42 TRELLIS.2 objects (\cref{app:targets}). $^b$32 objects per backbone whose
subsets are expressible. $^c$49 objects; identical to the reference on every
object. $^d$49 objects.}
\label{tab:partition-full}
\centering\footnotesize
\setlength{\tabcolsep}{2.8pt}
\begin{tabular}{l ccccc ccccc}
\toprule
& \multicolumn{5}{c}{Direct3D-S2} & \multicolumn{5}{c}{TRELLIS.2} \\
\cmidrule(lr){2-6}\cmidrule(lr){7-11}
Variant & $F_{\rm nat}\uparrow$ & $C_\times\downarrow$ & $D_A\downarrow$ & $Q$ & Severe
        & $F_{\rm nat}\uparrow$ & $C_\times\downarrow$ & $D_A\downarrow$ & $Q$ & Severe \\
\midrule
\multicolumn{11}{l}{\textbf{(e) Partition and active-set size}}\\
\rowcolor{oursrow}coarse-initialized (reference) & .929 & 2.01 & .014 & .790 & 3 & .869 & 25.6 & .061 & .707 & 7 \\
random, seed 0       & .944 & 2.12 & .014 & .790 & 2  & .873 & 9.78 & .051 & .707 & -- \\
random, seed 1       & .944 & 2.05 & .014 & .790 & -- & .873 & 10.3 & .053 & .707 & -- \\
random, seed 2       & .943 & 2.11 & .015 & .790 & -- & .875$^d$ & 10.5 & .049 & .707 & -- \\
$\rho=.99$           & .953 & 1.43 & .008 & .779 & 1  & .898$^a$ & 8.75 & .017 & .681 & -- \\
propagation, probes and refresh only$^b$ & .938 & $\mathbf{1.13}$ & .007 & .760 & 1 & .893 & 3.29 & .027 & .666 & -- \\
\midrule
\multicolumn{11}{l}{\textbf{(f) Retired-token context, all else fixed}}\\
removed from attention     & .939 & 1.51 & .014 & .790 & -- & -- & -- & -- & -- & -- \\
isolation-hook control$^c$ & .933 & 2.05 & .014 & .791 & 3  & .869 & 25.6 & .061 & .707 & 7 \\
per-layer cached context$^d$ & $\mathbf{.955}$ & 1.18 & $\mathbf{.005}$ & .758 & 1 & $\mathbf{.904}$ & $\mathbf{1.07}$ & $\mathbf{.022}$ & .671 & 1 \\
\bottomrule
\end{tabular}
\end{table}

\paragraph{Partition and context.}
\Cref{tab:partition-full} reports the controls summarized in
\cref{tab:partition} with all metrics. In panel~(e), the refresh rule is fixed and
the random partitions execute exactly the reference's queries; random
partitions of the same size reach slightly higher native fidelity than the coarse-initialized
partition (paired, $+1.4$ and $+0.4$ points, averaged over three seeds), and
fidelity rises further at $\rho=.99$ and with propagation, probes, and
refreshes alone. This control, with the final configuration on fifty
objects, supersedes an earlier twelve-object comparison. In panel~(f), only
the context supplied by retired tokens changes (refreshes, and hence queries,
follow from the residual rule): the isolation hook alone
reproduces the reference exactly, and each layer's cached hidden state as
context raises $F_{\rm nat}$ by $2.2$ and $3.6$ points (95\% CIs $[1.4,3.0]$
and $[3.1,4.2]$) and removes nearly all added components on TRELLIS.2.

\subsection{Unavailable Measurements}
\label{app:targets}

Dashes are unavailable measurements, not zeroes; daggers mark incomplete
aggregates. The no-refresh and late-refresh TRELLIS.2 configurations have 47
and 48 quality records (out-of-memory failures in mesh postprocessing), and
block~(a)'s paired comparisons use the 46 common objects. At $\rho=.99$, eight
TRELLIS.2 objects fall back to dense execution; quality uses the remaining 42,
while the query fraction includes all fifty. In panel~(b), the TRELLIS.2
embedding-K/V result has four objects, and the other TRELLIS.2 retired-state
settings cannot produce distinct executions.

\FloatBarrier
\section{Additional Qualitative Results}
\label{app:failures}

\subsection{Full Backbone Comparisons}

The full plates show \texttt{truck\_020}, \texttt{boat\_013},
\texttt{mug\_027}, \texttt{helmet\_009}, and \texttt{piano\_034}.
Before inspecting comparisons, we select the five largest Direct3D-S2
latent token counts among objects with at least ten native components
and at least 50\% of faces in the largest component.
The main figure shows the first three rows in this fixed order.
This emphasizes complex objects; it is not a random qualitative sample.

Every cell uses one canonical front view with shared camera and lighting
across methods, framed by the native mesh. There is no per-method
alignment, crop rescaling, or component removal. A single view can hide
defects and does not constitute a texture-fidelity or human-preference study.

\subsection{Rule-Selected Examples}
\label{app:rule-plates}

To show typical cases without choosing them by hand, we also
select five objects at random on each backbone with seed 19564. Every method is shown from two fixed views
(elevation $25^\circ$, azimuths $35^\circ$ and $215^\circ$) under one framing
per object; captions give $F_{\rm nat}$, $C_\times$, and $A_\times$.
Regenerating these objects reproduces the main-table $F_{\rm nat}$ within
$.02$ for all ten.

\paragraph{Where the damage is.}
\Cref{fig:diff-d3-random,fig:diff-t2-random}
color the same objects by surface error: the native surface by its distance
to the output (missing surface) and the output by its distance to the native
(extra surface), from zero (dark) to four fine voxels or more (yellow).
On Direct3D-S2, \METHOD's errors stay confined to a few regions, whereas
Fast3Dcache, Fast-SAM3D, and RAS spread error over much of the surface.

\begin{landscape}
\begin{figure}[H]
\centering
\begin{minipage}[t]{.485\linewidth}
\centering
\includegraphics[width=\linewidth]{figures/figure4/figure4_d3s2.png}
\caption{\textbf{Full Direct3D-S2 comparison.}
All five preselected objects; the first three also appear in
\cref{fig:qualitative}. Columns: native, Retire3D, Fast3Dcache,
Fast-SAM3D, RAS.}
\label{fig:qualitative-d3-full}
\end{minipage}\hfill
\begin{minipage}[t]{.485\linewidth}
\centering
\includegraphics[width=\linewidth]{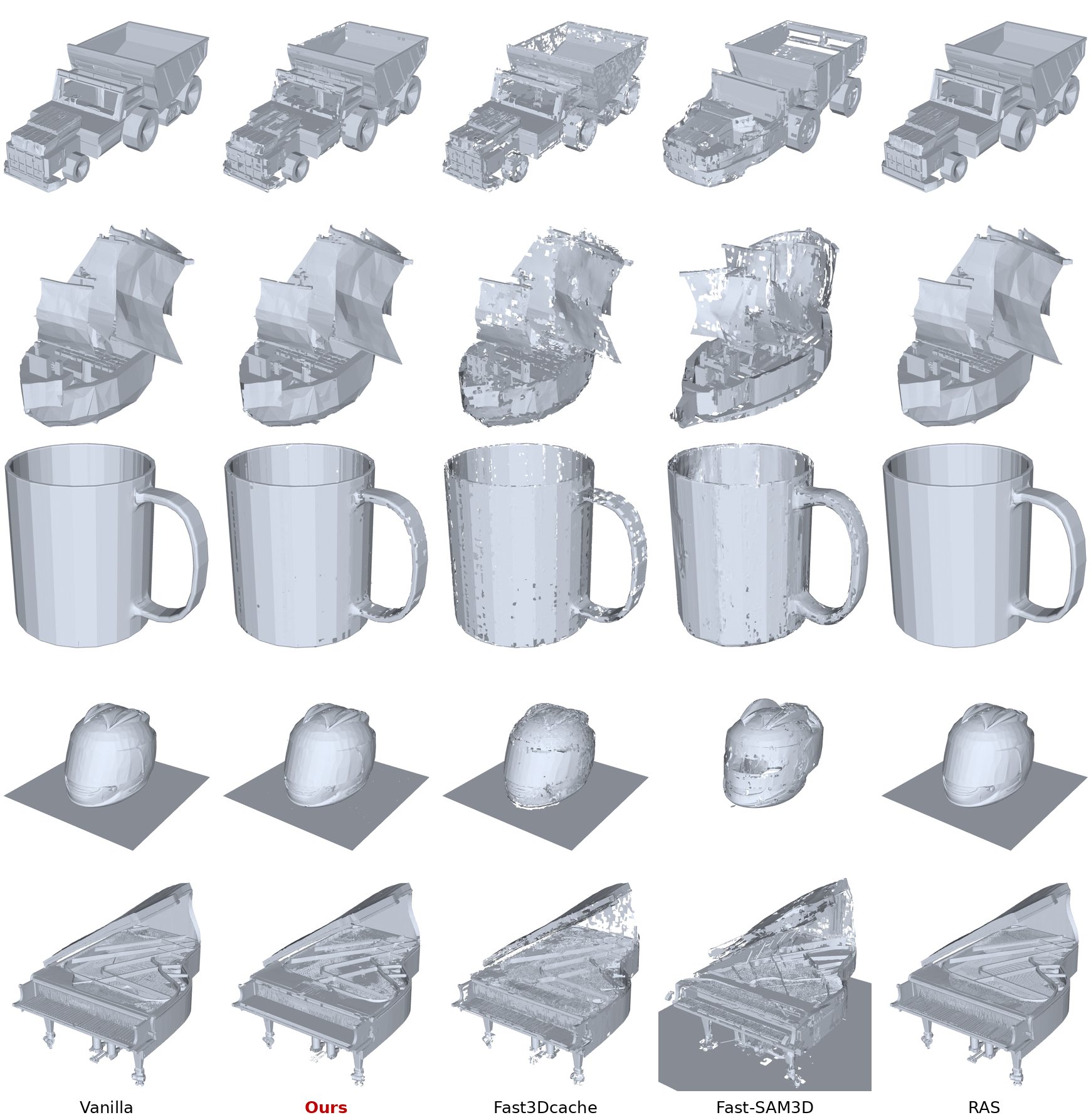}
\caption{\textbf{Full TRELLIS.2 comparison.}
The same objects, method order, and display protocol as
\cref{fig:qualitative-d3-full}.}
\label{fig:qualitative-t2}
\end{minipage}
\end{figure}
\end{landscape}

\begin{landscape}
\begin{figure}[H]
\centering
\includegraphics[width=\linewidth,height=.86\textheight,keepaspectratio]{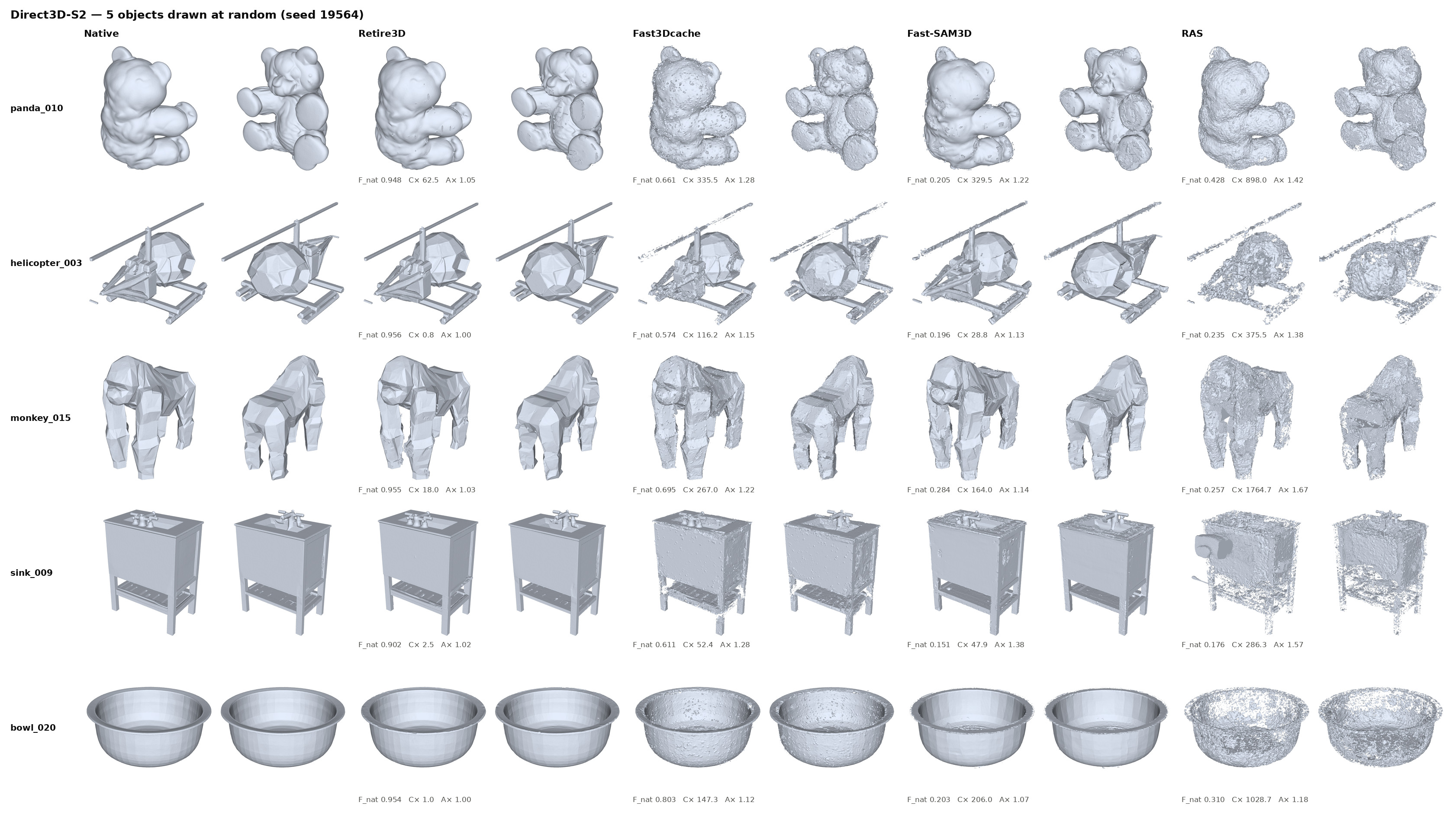}
\caption{\textbf{Direct3D-S2, five objects drawn at random.}}
\label{fig:rule-d3-random}
\end{figure}
\end{landscape}

\begin{landscape}
\begin{figure}[H]
\centering
\includegraphics[width=\linewidth,height=.86\textheight,keepaspectratio]{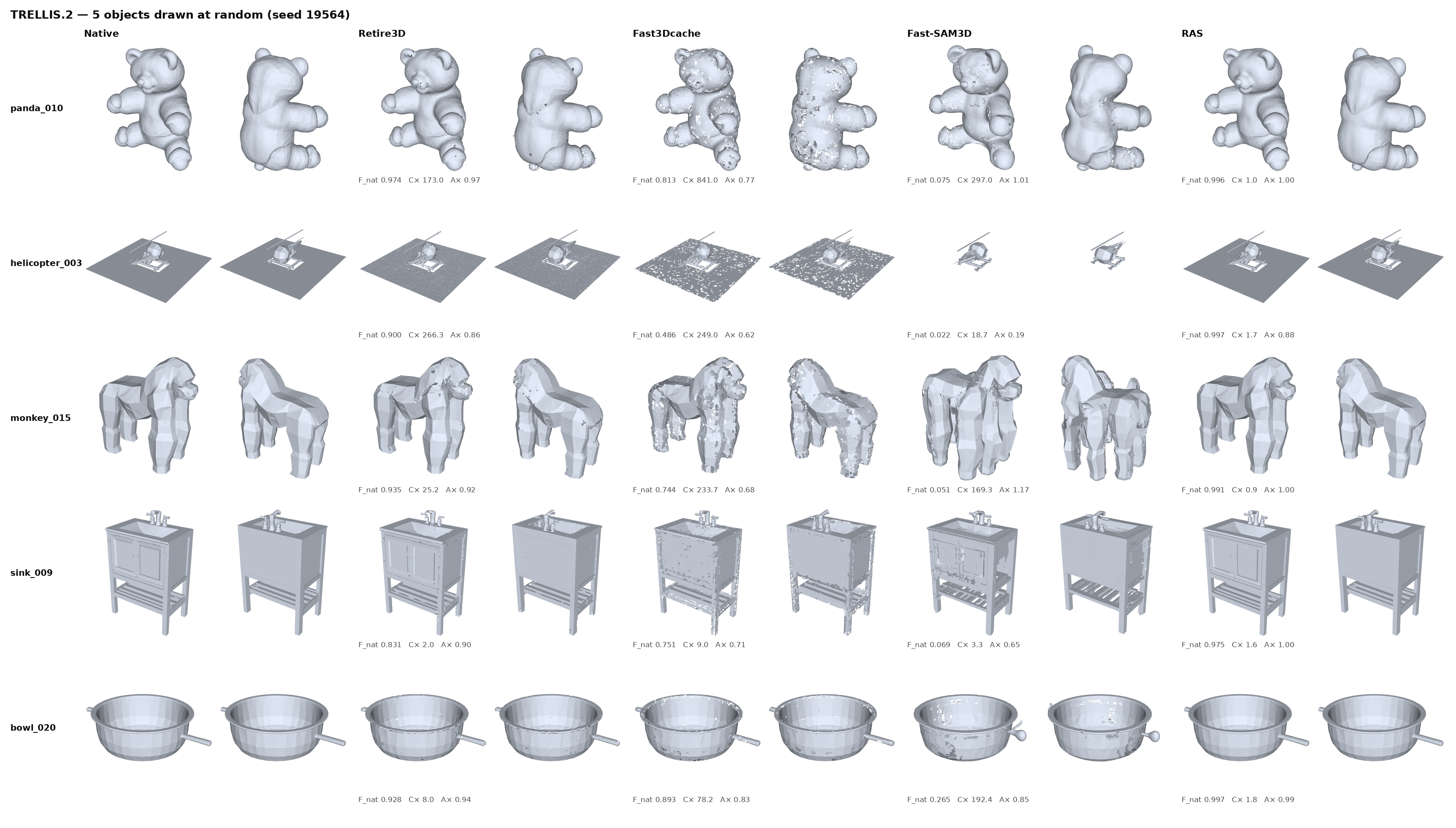}
\caption{\textbf{TRELLIS.2, five objects drawn at random.}}
\label{fig:rule-t2-random}
\end{figure}
\end{landscape}

\begin{landscape}
\begin{figure}[H]
\centering
\includegraphics[width=\linewidth,height=.86\textheight,keepaspectratio]{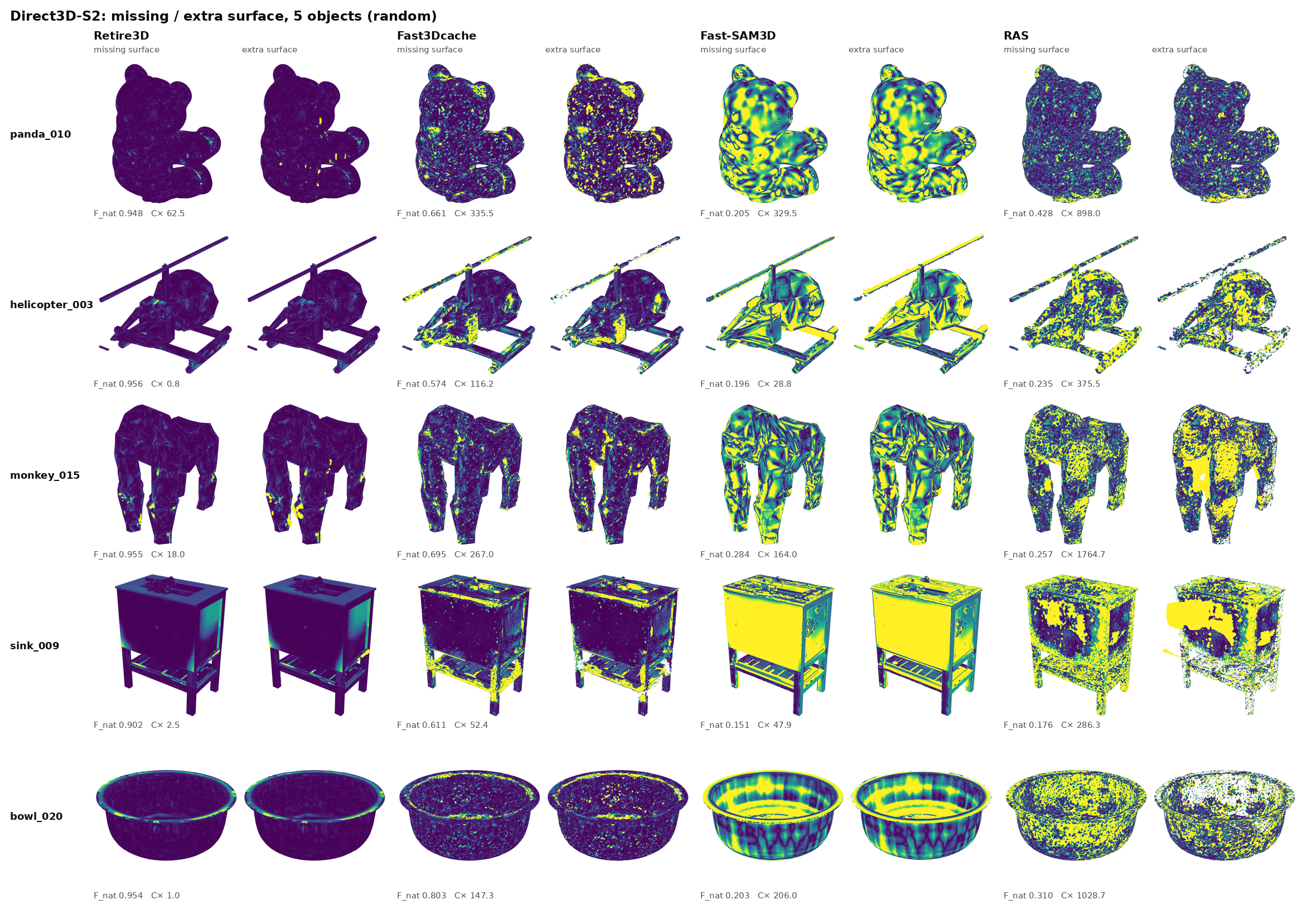}
\caption{\textbf{Missing and extra surface, Direct3D-S2, random objects.}}
\label{fig:diff-d3-random}
\end{figure}
\end{landscape}

\begin{landscape}
\begin{figure}[H]
\centering
\includegraphics[width=\linewidth,height=.86\textheight,keepaspectratio]{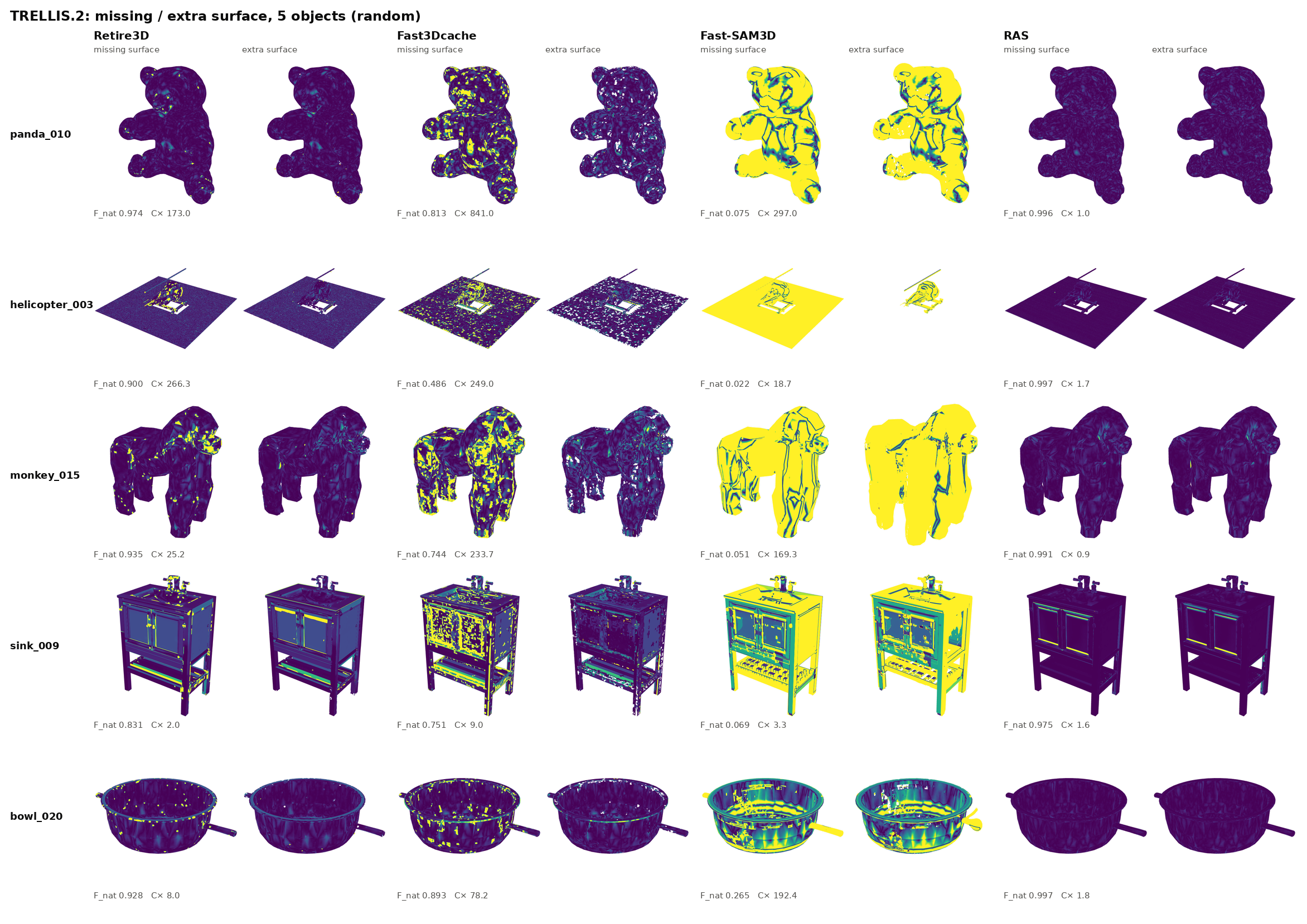}
\caption{\textbf{Missing and extra surface, TRELLIS.2, random objects.}}
\label{fig:diff-t2-random}
\end{figure}
\end{landscape}

\clearpage
\endgroup

\end{document}